\documentclass[letterpaper]{article} 
\usepackage{aaai2027}
\nocopyright 
\usepackage[hyphens]{url} 
\usepackage{graphicx} 
\usepackage{natbib} 
\usepackage{caption} 
\usepackage{amsmath,amssymb}
\usepackage{array}
\usepackage{booktabs}

\newtheorem{proposition}{Proposition}
\newtheorem{lemma}{Lemma}

\newtheorem{observation}{Observation}
\newcommand{\R}{\mathbb{R}}
\newcommand{\C}{\mathbb{C}}
\newcommand{\erank}{\mathrm{erank}}
\graphicspath{{figs/}{../figs/}}

\title{Time Is a Rotation: JEPA with Unitary Spectral Dynamics\\
for Multivariate Time Series}
\author{
    Gary Simethy\corresponding,
    Daniel Ortiz-Arroyo,
    Petar Durdevic
}
\affiliations{
    Department of Energy, Aalborg University\\
    Esbjerg, Denmark\\
    \{gasi, doa, pdl\}@energy.aau.dk
}

\begin{document}
\maketitle

\begin{abstract}
Joint-embedding predictive architectures (JEPAs) learn representations by predicting
one latent view from another, but existing time-series JEPAs use black-box predictors
that cannot compose across horizons, are undefined between samples, and fail opaquely
on stochastic data. We propose \textbf{PhaseJEPA}, a spectral JEPA that replaces the
learned predictor with a closed-form unitary phase rotation $z \mapsto e^{i\omega\tau} z$
(optionally damped) on complex, frequency-indexed latents. Staying on the unit circle
drives extrapolation: at $5\times$ the training range, PhaseJEPA beats a matched damped
diagonal state-space control by $2.6\times$ and a dense linear generator by $6.1\times$.
PhaseJEPA predicts at any continuous horizon, supports irregular sampling through a
nonuniform discrete Fourier transform (NUDFT) set encoder, and recovers frequencies and
lead--lag delays with no model order supplied. In the noiseless realizable setting,
per-mode phase codes minimize prediction loss, and we observe an empirical \emph{rank law}:
effective rank (active latent dimensions) tracks the predictable components a window can
resolve. Across nine training recipes on stochastic real data, regularizers shift
effective rank ninetyfold without turning higher rank into downstream gains, graded
against a randomly initialized encoder. Across 18 real and simulated systems, effective
rank also serves as a method-specific diagnostic against linear baselines ($r=-0.68$):
ambient data yield low-rank representations where linear baselines win, whereas on
high-rank deterministic dynamics (Lorenz-96) PhaseJEPA achieves $2\times$ lower error.
\end{abstract}

\begin{links}
    \link{Code}{https://github.com/AAU-Multimodal-Reasoning-Research-Group/phasejepa}
\end{links}

\section{Introduction}\label{sec:intro}

Predicting in latent space has become a central paradigm in self-supervised
representation learning. JEPA-family methods train an encoder by predicting the latent
representation of masked or future content rather than reconstructing raw inputs,
avoiding pixel- or sample-level noise
\citep{lecun2022path,assran2023ijepa,bardes2024vjepa2}. Recent work replaces their
exponential-moving-average (EMA) anti-collapse heuristics with provable marginal
distribution shaping via SIGReg, which applies one-dimensional normality tests to
random latent projections \citep{balestriero2025lejepa}. Time series should be an ideal domain because prediction is native there, yet
existing temporal JEPAs \citep{ennadir2024tsjepa,brainjepa2024} keep \emph{an
unconstrained learned predictor}. A learned predictor $P_\tau$ mapping across a time
gap $\tau$ can only be queried within its training range, does not compose across
horizons ($P_{\tau_1+\tau_2} \ne P_{\tau_2}\!\circ\!P_{\tau_1}$), is undefined
between discrete samples, and offers little insight into the learned dynamics.
Meanwhile, cross-channel dependence and irregular sampling remain central challenges
for multivariate time series (MVTS) \citep{chronos2,mira2025}.

For stationary, oscillatory time series, the transformation relating context and
target is time translation. We model such series as norm-preserving dynamics with a
finite discrete (pure-point) spectrum: on any finite-dimensional representation where
translation acts linearly and preserves norm, it diagonalizes into a unitary phase
rotation (linearity and exact composition alone yield a general matrix exponential
$e^{G\tau}$ with an unconstrained generator matrix $G$, which we include as a
control). We therefore constrain the latent $z$ to be complex and frequency-indexed,
and the predictor to be
\begin{equation}
  P_\tau z \;=\; e^{(\sigma + i\omega)\tau} \odot z, \qquad \tau \in \R,
\label{eq:rotation}
\end{equation}
with learnable frequencies $\omega$, elementwise product $\odot$, and $\sigma{=}0$ by
default (optionally context-conditioned, damped with $\sigma\!\le\!0$, or
second-order). Under this
structure, the encoder minimizes prediction error by discovering coordinates in which
the data evolve diagonally, i.e.\ finite-dimensional Koopman eigenfunctions with the
discrete Fourier transform as the linear special case. Prediction is parameter-free
given $\omega$, horizons compose exactly for the base model, $\tau$ is continuous,
$|z|$ captures shift-invariant content while phases carry timing, and cross-channel
phase differences yield lead--lag delays.

\paragraph{Contributions.}
\begin{itemize}
\item \textbf{Method.} PhaseJEPA: unitary spectral latent dynamics trained with a
  fixed objective ($0.1$ prediction loss $+$ $0.9$ SIGReg marginal shaping, no EMA
  teacher, no stop-gradient), an NUDFT set encoder for irregular observations, and
  closed-form readouts for forecasting, lead--lag delays, and anomaly scoring.
\item \textbf{Theory and empirical diagnostic.} In the noiseless, sub-Nyquist
  realizable setting, per-mode phase codes minimize prediction loss
  (Prop.~\ref{prop:codes}); unitarity removes predictor-side collapse while SIGReg
  remains essential on the encoder (Prop.~\ref{prop:collapse}); and a proved
  phase-code entropy identity plus resolution bound (Lemmas~\ref{lem:entropy}--\ref{lem:dpss},
  Prop.~\ref{thm:ranklaw}) complements an empirical \emph{rank-law diagnostic}
  (Obs.~\ref{obs:ranklaw}) relating effective rank to resolvable predictable structure.
\item \textbf{Failure atlas.} On stochastic clinical data (PhysioNet-2012), nine training
  recipes (3 seeds each) move effective rank over a ninetyfold range into five regimes,
  yet only three clear a randomly initialized encoder beyond its seed spread and the two
  highest-rank recipes score \emph{below} it.
\item \textbf{Evidence under spectral structure.} A controlled structural ladder
  quantifies the unit-circle constraint: at $5\times$ the training range, a matched
  damped diagonal control incurs $2.6\times$ higher error and a dense linear generator
  $6.1\times$. We further demonstrate empirical frequency and asynchronous lead--lag
  recovery, sub-Rayleigh resolution, an 18-system diagnostic linking effective rank to
  linear-baseline competitiveness, and a 2-D spatial translation transplant.
\end{itemize}
Our framing is representation learning and extrapolation under stationary,
phase-structured dynamics with a measured scope boundary, not state-of-the-art
real-world forecasting; we report both sides of that boundary throughout.

\section{Related Work}\label{sec:related}

\paragraph{Prediction as latent rotation.} Closest to ours is Polar Prediction
\citep{fiquet2023polar}, which learns a complex-pair basis for single-step video
phase advance. PhaseJEPA instead learns global frequency-indexed MVTS latents with a
continuous $\tau$-parameterized rotation, cross-channel delays, irregular-observation
encoding, and rank analysis. \citet{mondal2024koopman} also learn diagonal complex
Koopman operators whose imaginary eigenvalues act as frequencies, but default to
damped poles ($\mu{=}{-}0.2$, matching our $\sigma\!\le\!0$ damped control) and train
with a decoder, state-prediction loss, fixed step size, and actions in reinforcement
learning. We differ in enforcing the undamped unit circle, decoder-free JEPA training,
continuous $\tau$, closed-form readouts, and effective-rank diagnostics. Equivariant
world models learn conditional neural group actions
\citep{garrido2024iwm,seqjepa2025}, while concurrent JEPAs use learned dense unitaries
\citep{radha2026uwmjepa} or discrete block rotations \citep{jha2026brojepa} rather
than continuous-time translation. Diagonal state-space models
\citep{gu2022s4d,orvieto2023lru}, selective state spaces \citep{gu2024mamba},
RoPE \citep{su2024roformer}, and FITS \citep{xu2024fits} use internal rotations,
whereas our rotation acts on the exported latent and conditions only on $|z|$ to
preserve equivariance.

\paragraph{JEPA and Koopman for time series.} Latent prediction dates to CPC
\citep{oord2018cpc}, whose per-step learned heads we replace with one continuous
operator. Temporal JEPAs use learned predictors for representation learning
\citep{ennadir2024tsjepa,brainjepa2024}, physics-informed forecasting
\citep{nie2026physjepa}, and event detection \citep{he2026scjepa,petersen2026hepa};
LeNEPA \citep{lenepa2026} also pairs SIGReg with no EMA, keeping a learned predictor
and real latents. \citet{koopmanjepa2026} analyze a near-identity predictor
($\omega{=}0$ limit of Eq.~\eqref{eq:rotation}) that extracts static Koopman
invariants as in slow feature analysis (SFA; \citealp{wiskott2002sfa}). Classical
dynamic mode decomposition (DMD) and Koopman methods
\citep{mezic2005spectral,schmid2010dmd} use fixed observables, and deep Koopman
forecasters \citep{lusch2018deep,liu2023koopa} train with decoders; decoder-free JEPA
training is what couples SIGReg to the rank analysis.

\paragraph{Frequency, irregularity, and collapse.} Signal-space self-supervised
learning \citep{yue2022ts2vec,dong2023simmtm,goswami2024moment} and spectral-input
methods \citep{fu2025fmei} do not make prediction itself a group action in latent
space. Irregular-sampling models attend over timestamps
\citep{shukla2021mtan,chen2023contiformer,zhang2024tpatchgnn}; we make both encoder
and predictor continuous in $\tau$. Beyond inheriting SIGReg
\citep{balestriero2025lejepa}, we show unitarity removes predictor-side collapse
(Prop.~\ref{prop:collapse}) and gives a moment-matched $\chi^2$ score, complementing
concurrent JEPA identifiability and low-rank theory
\citep{klindt2026lejepa,cui2026jepatheory} and Fourier/torus phase theory
\citep{guth2022phase,sanborn2023bispectral,dorrell2023actionable,ranmilo2024complex}.

\section{PhaseJEPA}\label{sec:method}

\begin{figure*}[t]
\centering
\includegraphics[width=0.85\textwidth]{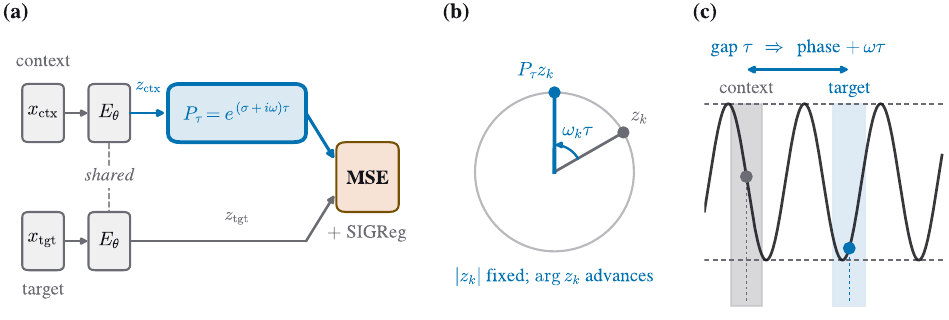}
\caption{PhaseJEPA architecture and dynamics. (a) A shared encoder maps context and
target windows to complex latents; the predictor is the closed-form rotation
$P_\tau = e^{(\sigma+i\omega)\tau}$, and SIGReg shapes the encoder marginal.
(b) Prediction advances mode $k$'s phase by $\omega_k\tau$. (c) In the time domain,
amplitude stays fixed while sampled phase advances by $\omega\tau$, so any continuous
gap is one multiplication.}
\label{fig:method}
\end{figure*}

\begin{table}[t]
\centering\small
\setlength{\tabcolsep}{3.5pt}
\begin{tabular}{@{}p{0.96\columnwidth}@{}}
\toprule
\textbf{Pipeline 1: PhaseJEPA Training and Closed-Form Readouts} \\
\midrule
\textbf{Input:} Window pairs $(x_{\mathrm{ctx}}, x_{\mathrm{tgt}})$ of span $W$ at
continuous gap $\tau$; shared encoder $E_\theta$ (strided 1-D CNN with no global
pooling, or NUDFT set encoder); log-spaced bank $\omega \in [0.005, 0.2]$ cyc/sample
($D{=}32$ modes, $64$ hidden units). \\
\textbf{1. Encode (no EMA, no stop-grad):} $z_{\mathrm{ctx}} = E_\theta(x_{\mathrm{ctx}})$,
$z_{\mathrm{tgt}} = E_\theta(x_{\mathrm{tgt}}) \in \C^{C\times D}$ (shared across $C$ channels). \\
\textbf{2. Predict:} $\hat z_{\mathrm{tgt}} = P_\tau z_{\mathrm{ctx}} = e^{(\sigma+i\omega)\tau} \odot z_{\mathrm{ctx}}$ ($\sigma{=}0$ default). \\
\textbf{3. Objective:} $\mathcal{L} = 0.1\,\mathcal{L}_{\mathrm{pred}}(\hat z_{\mathrm{tgt}}, z_{\mathrm{tgt}}) + 0.9\,\mathrm{SIGReg}(z)$,
where $\mathcal{L}_{\mathrm{pred}}$ is complex MSE (point) or 8-sample energy score,
and SIGReg applies 64 random 1-D Epps--Pulley tests against $\mathcal{N}(0,1)$.
Default: AdamW ($\mathrm{lr}{=}10^{-3}$, $\mathrm{wd}{=}10^{-2}$), batch $256$,
$3{,}000$ steps, $W{=}64$, $\tau \sim U[1,32]$. \\
\textbf{4. Frozen readouts:} (i) \emph{Forecasting}: ridge $r$ on in-window pairs
$(P_u z, x(t_0{+}u))$ ($u\!\in\![0,W)$ from window start $t_0$), query
$\hat x(t_0{+}h){=}r(P_h z)$ at any $h$; (ii) \emph{Classification}: linear probe on
$|z|$; (iii) \emph{Lead--lag}: $\arg(z_{i,k}\bar z_{j,k})/\omega_k$ across channels
$i,j$ (coherence-weighted, conjugate $\bar z$); (iv) \emph{Anomaly}:
$\|P_\tau z_{\mathrm{ctx}}{-}z_{\mathrm{tgt}}\|^2$ $+$ moment-matched $\chi^2_\nu$
on $\|z\|^2$. \\
\bottomrule
\end{tabular}
\caption{Canonical PhaseJEPA pipeline, objective weights, and closed-form readouts.
Variants override only $\sigma\!\le\!0$, $|z|$-conditioned $\omega$, or
second-order $\dot\omega$ (text and Supp.~\S16).}
\label{tab:pipeline}
\end{table}

Figure~\ref{fig:method} and Table~\ref{tab:pipeline} summarize the complete pipeline.
Below we detail each component and its exact algebraic guarantees.

\paragraph{Encoders.} For regular grids, $E_\theta$ is a strided 1-D CNN with \emph{no
global pooling}, since temporal pooling imposes shift invariance and destroys phase.
For irregular observations, the \textbf{NUDFT set encoder} maps per-channel
observation sets $\{(t_i, v_i)\}$ (window-relative timestamps $t_i$ and values $v_i$)
via $\tilde z_k = \sum_i w_i v_i e^{-i\tilde\omega_k t_i}$ at learnable analysis
frequencies $\tilde\omega_k$ with 1-D Voronoi quadrature (midpoint spacing) weights $w_i$ and optional
sampling-density features, followed by a per-channel MLP. It is permutation-invariant,
accepts arbitrary timestamps with no imputation, and preserves window-start phase; we
treat irregular sampling as a free structural capability rather than an accuracy claim
over grid interpolation.

\paragraph{Predictor variants and composition.} The canonical predictor uses fixed
learnable $\omega \in \R^D$ with $\sigma{=}0$. Optional variants add per-mode damping
($\sigma \le 0$) or heads reading only the shift-invariant modulus $|z|$: a
multiplicative frequency correction for slow non-stationarity, or a frequency velocity
$\dot\omega$ advancing phase by $\omega\tau + \tfrac12\dot\omega\tau^2$ (nothing
conditions on phase, preserving equivariance). A gap curriculum over $\tau$ avoids
phase-wrapping local minima. Exact composition $P_{\tau_1+\tau_2} = P_{\tau_2}P_{\tau_1}$
holds for fixed $\omega$ (damped or undamped) and for undamped $|z|$-conditioned
$\omega$ (since $|P_\tau z| = |z|$); the second-order variant does \emph{not} satisfy
$P_{\tau_1+\tau_2}=P_{\tau_2}P_{\tau_1}$ on $z$ alone with fixed $\dot\omega$ due to
the cross term $\dot\omega\tau_1\tau_2$, and composes only on the joint state
$(z,\omega)$.

\paragraph{Losses and collapse control.} Context and target share $E_\theta$ with no
EMA teacher and no stop-gradient. The prediction loss is either complex MSE (point
loss) or the 8-sample \textbf{energy score} (multivariate CRPS;
\citealp{gneiting2007scoring}) over draws
$X_s = P_\tau z_{\mathrm{ctx}} + \sigma_\phi(|z|,\tau)\varepsilon_s$ with learned
spread head $\sigma_\phi$ and standard complex Gaussian draws $\varepsilon_s$. This
penalizes predictive spread linearly without the $-\log\sigma_\phi$ collapse incentive
of Gaussian NLL (\S\ref{sec:atlas}). The combined objective is fixed across experiments
at $0.1\,\mathcal{L}_{\mathrm{pred}} + 0.9\,\mathrm{SIGReg}$ (Table~\ref{tab:pipeline}).

\paragraph{Closed-form readouts and $\chi^2$ calibration.} All four readouts consume a
frozen latent (Table~\ref{tab:pipeline}). Forecasting fits one in-window ridge
regressor $r$ on pairs $(P_u z, x(t_0{+}u))$ over in-window offsets $u\!\in\![0,W)$
(from window start $t_0$) and queries $r(P_h z)$ at any continuous horizon $h$;
lead--lag works even across asynchronously sampled channels. Anomaly scoring is a free
by-product combining prediction error with $\|z\|^2$. Because marginal 1-D normality
from SIGReg does not make latent coordinates independent, for realified
$z \in \R^{2CD}$, $\|z\|^2$ is a weighted sum of 1-dof chi-squared variables
$\sum_j \lambda_j \chi^2_{1,j}$ (where $\lambda_j$ are eigenvalues of
$M = \mathbb{E}[zz^\top]$) rather than an exact $\chi^2_{2CD}$ distribution. We
calibrate its null on normal training data alone via Welch--Satterthwaite moment
matching to a scaled $c\chi^2_\nu$, with participation ratio
$\nu = (\mathrm{tr}\,M)^2/\mathrm{tr}(M^2)$ and $c = \mathrm{tr}\,M/\nu$ (matrix
trace $\mathrm{tr}$) rather than entropic effective rank (\S\ref{sec:theory}). When
thresholding $\|z\|^2$ at significance level $\alpha{=}0.05$ to flag anomalies on
held-out normal windows, this cuts the false-alarm rate from $26$--$58\%$ (under the
uncalibrated $\chi^2_{2CD}$ null) to $\le 1.9\%$ (Supp.~\S11).

\section{Theory}\label{sec:theory}

\paragraph{Roadmap.} Exact composition holds by construction of Eq.~\eqref{eq:rotation};
the theory explains what the unitary constraint costs and buys.
Prop.~\ref{prop:codes} shows that in the noiseless realizable limit, per-mode phase
codes minimize prediction loss (which is what the closed-form readouts exploit).
Prop.~\ref{prop:collapse} isolates collapse control: unitarity prevents collapse inside
$P_\tau$, shifting the burden to SIGReg on $E_\theta$. Lemmas~\ref{lem:entropy}--\ref{lem:dpss}
and Prop.~\ref{thm:ranklaw} characterize the latent rank of phase codes and the
resolution threshold of a finite window, motivating the empirical rank-law diagnostic
(Obs.~\ref{obs:ranklaw}) tested in \S\ref{sec:experiments}.

The data model is $x_c(t) = \sum_{k=1}^{K} a_k \sin(2\pi f_k (t - \delta_c) + \theta_k)
+ \varepsilon$, with amplitudes $a_k$, frequencies $f_k$, channel delays $\delta_c$,
independent uniform phases $\theta_k$, white noise $\varepsilon$ of variance $s^2$,
and window span $W$ starting at $t_0$. Effective rank \citep{roy2007effrank} is
$\erank(\Sigma) = \exp H(p)$, where $p$ are normalized eigenvalues of the centered,
channel-pooled realified latent covariance $\Sigma$ and $H$ is Shannon entropy in nats.
Proofs are in Supp.~\S1.

\begin{proposition}[Phase-code minimizers, noiseless limit]\label{prop:codes}
In the noiseless ($s^2{=}0$), realizable setting with sub-Nyquist frequencies
($f_k$ within the admissible bank $\le 0.2$ cycles/sample), a marginal constraint
excluding $E_\theta\equiv 0$, and gaps containing two incommensurate values, the per-mode
phase codes $z_k = \rho(a_k)\, e^{i(\theta_k + 2\pi f_k t_0)}$ ($\rho$ fixed by the
encoder, $\omega_k = \pm 2\pi f_k$, $z_{c,k} = e^{-i\omega_k \delta_c} z_k$) achieve
zero prediction loss under~\eqref{eq:rotation}, up to per-mode phase gauge,
permutation, and conjugation.
\end{proposition}

Proposition~\ref{prop:codes} does \emph{not} establish theoretical frequency
identifiability: higher-order characters (integer combinations $\sum_k m_k f_k$ for
$m \in \mathbb{Z}^K$) also achieve zero prediction loss, though as deterministic
products of first-order codes they add no predictive content. That training under SIGReg
selects first-order codes and recovers frequencies (MAE $10^{-5}$ cycles/sample, recall
$1.000 \pm 0.000$, 5 seeds) and delays ($0.0019 \pm 0.0006$ samples under energy score,
$0.0054 \pm 0.0033$ under point loss) is an \emph{empirical} finding. Likewise, $|z|$
is a maximal shift-invariant statistic only when the mode frequencies are
\emph{rationally independent}; under an integer relation $\sum_k m_k f_k = 0$ (e.g.\
$\omega_2 = 2\omega_1$), phase couplings $\prod_k z_k^{m_k}$ (such as
$\arg z_2 - 2\arg z_1$) are additional shift invariants not recoverable from $|z|$.

\begin{proposition}[What unitarity does and does not give]\label{prop:collapse}
(a) $\|P_\tau z\| = \|z\|$ at $\sigma{=}0$: no norm shrinkage or rank reduction through
$P_\tau$ can reduce prediction loss. (b) Encoder-side collapse (constant or shrunken
$E_\theta$, including $E_\theta\equiv 0$) remains a minimizer of prediction loss alone;
a marginal constraint is required to exclude it.
\end{proposition}

Empirically, removing SIGReg causes \emph{scale} collapse (mean modulus
$\overline{|z|}\approx 0.004$) while residual noise keeps $\erank$ high, so rank-only
collapse metrics \citep{jing2022dimensional} miss it.

\begin{lemma}[Entropy formula]\label{lem:entropy}
For independent uniform-phase codes $z_k = \rho_k e^{i(\theta_k + \omega_k t_0)}$,
the realified covariance is diagonal with paired eigenvalues
$\mathbb{E}[\rho_k^2]/2$, so $\erank = 2\exp H(q)$ with normalized mode energies
$q_k \propto \mathbb{E}[\rho_k^2]$.
\end{lemma}

\begin{lemma}[Dirichlet--Gram threshold]\label{lem:dpss}
For two tones separated by frequency $\Delta f$, the window Gram matrix has
off-diagonal $D_W(\Delta f) = \sin(\pi\Delta f W)/\sin(\pi\Delta f)$ and smallest
eigenvalue $\lambda_{\min} \approx W(\pi\Delta f W)^2/6$. Least-squares separation
from one noisy window has variance $\propto s^2/\lambda_{\min}$, while merging two
tones incurs beat-drift error $\approx \mathcal{E}\min(2, (\pi\Delta f\,\tau_{\max})^2)$
(signal energy $\mathcal{E}$, longest training gap $\tau_{\max}$). Equating the two
gives the general signal-to-noise (SNR)-dependent Rayleigh threshold
\begin{equation}
  (\Delta f W)^\ast \;\propto\; \left(\frac{s^2 W}{\mathcal{E}\,\tau_{\max}^2}\right)^{1/4},
\label{eq:rayleigh}
\end{equation}
which reduces to $\big(s^2/(\mathcal{E}W)\big)^{1/4}$ when $\tau_{\max}\propto W$.
\end{lemma}

Near the threshold we hypothesize that the trained encoder attains the Cram\'er--Rao
scaling $s^2/\lambda_{\min}$; away from it ($\lambda_{\min}\approx W$) no efficiency
assumption is needed. Unlike classical sub-Rayleigh estimators
\citep{schmidt1986music,candes2014superres}, Eq.~\eqref{eq:rayleigh} describes the
resolution threshold of a learned representation.

\begin{proposition}[Rank of a phase code]\label{thm:ranklaw}
Let the encoder output be a phase code supported on a set $S$ of distinct,
phase-independent sources ($z_k=\rho_k e^{i(\theta_k+\omega_k t_0)}$ for $k\in S$,
$z_k=0$ otherwise). (a) Then $\erank=2\exp H(q)$ with normalized
$q_k\propto\mathbb{E}[\rho_k^2]$ indexed by sources (equal energies give $2|S|$).
(b) Adding independent estimation noise of variance $V$ per real coordinate (equal
populated eigenvalue $\lambda$ across sources) gives
\[
\erank = 2|S| + (2D-2|S|)\tfrac{V}{\lambda}\Big(1+\ln\tfrac{\lambda}{V}\Big)
+ O\!\Big(\big(\tfrac{V}{\lambda}\big)^{2}\ln\tfrac{\lambda}{V}\Big).
\]
With $V\sim s^2/\lambda_{\min}$, $\erank$ is invariant to noise for
$s^2\ll\lambda\lambda_{\min}/(2D)$ and drifts \emph{upward} outside it, while tone
merging drives it \emph{downward}.
\end{proposition}

\begin{figure*}[t]
\centering
\includegraphics[width=0.79\textwidth]{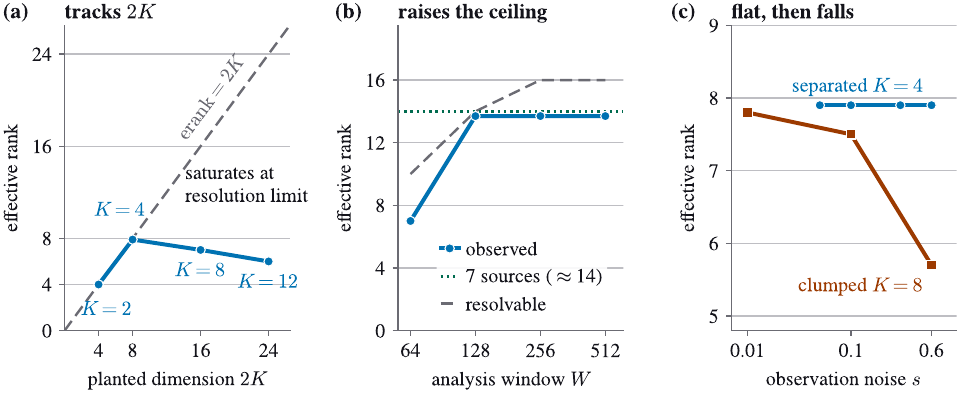}
\caption{The empirical rank law. (a) Effective rank tracks planted dimension $2K$
while tones are resolvable, then falls as tones merge ($7.9$ at $2K{=}8$, $7.0$ at
$16$, $6.0$ at $24$). (b) Widening $W$ lifts saturation to $13.7$; dotted line marks
$14$ (seven populated sources, $13.88$ at our batch size), leaving one of eight
resolvable sources unpopulated. (c) Rank is flat in noise on separated tones (blue)
and falls only near the resolution threshold (orange).}
\label{fig:ranklaw}
\end{figure*}

\begin{observation}[Empirical rank law]\label{obs:ranklaw}
Distinct from the proved phase-code identity (Prop.~\ref{thm:ranklaw}), we empirically
observe across trained encoders that $\erank$ tracks resolvable predictable structure
as a ceiling: it equals $2K$ when tones are resolvable, rises as $W$ widens, saturates
when tones clump, and stays flat in noise away from the threshold. Across $18$ real
and simulated MVTS benchmarks (\S\ref{sec:experiments}), it also acts as a diagnostic
correlated with error relative to linear baselines (Pearson $r=-0.68$, $p=0.002$;
partial $r=-0.67$ controlling channels, length, and baseline difficulty;
Figs.~\ref{fig:ranklaw},~\ref{fig:scaling}).
\end{observation}

Observation~\ref{obs:ranklaw} is empirical, not derived: Lemma~\ref{lem:dpss} compares
two designated codes rather than bounding all encoders, and a trained network reaches
an equilibrium between prediction and SIGReg rather than minimizing either. The
finite-sample plug-in $\erank$ estimate at our batch size is slightly biased downward
($3.99$, $7.96$, $13.88$ for $2,4,7$ equal-energy sources). Thus Fig.~\ref{fig:ranklaw}b's
plateau at $13.7$ out to $W{=}512$ reflects seven populated sources out of eight
resolvable ones, an open optimization discrepancy recorded in Supp.~\S1.

\section{The Failure Atlas: Stochastic Data}\label{sec:atlas}

When predicting noisy clinical vital signs several hours ahead, only a small fraction
of their variation is predictable from past windows. To test how latent-prediction
objectives behave in this low-predictability regime, we trained nine fixed
loss-and-regularizer recipes on the PhysioNet-2012 ICU mortality benchmark
\citep{silva2012physionet} (3 seeds) and graded each against an untrained encoder
(Table~\ref{tab:atlas}).

\begin{table}[t]
\centering\small
\setlength{\tabcolsep}{2pt}
\begin{tabular}{@{}lcclc@{}}
\toprule
Loss / regularizer & $\erank$ & scale & regime & $\Delta$ROC \\
\midrule
point + SIGReg & 2.9 & .68 & cuts unpred.\ dims & $\mathbf{+.062}$ \\
SIGReg heavy & 11.6 & .93 & rank past the law & $+.048$ \\
NLL + whiten + density & 1.0 & .26 & circle collapsed & $+.040$ \\
NLL + cov.\ whiten & 1.0 & .25 & circle collapsed & $+.016$ \\
$\beta$-NLL + cov.\ whiten & 1.0 & .16 & circle collapsed & $+.005$ \\
energy score & 1.0 & .29 & circle collapsed & $+.002$ \\
point + cov.\ whiten & 2.2 & .18 & cuts unpred.\ dims & $+.000$ \\
trace-norm.\ whiten$^\dagger$ & 30.6 & .14 & seed-unstable & $-.041$ \\
corr.\ whitening & 90.3 & .15 & amplifies noise & $-.054$ \\
\bottomrule
\end{tabular}
\caption{Nine fixed loss-and-regularizer recipes on PhysioNet-2012 (3-seed means; 48
complex modes realified to 96 coordinates, channels pooled, centered; \emph{scale} is
mean modulus). $\Delta$ROC is the in-hospital mortality AUROC gain of a linear probe on
$|z|$ over a randomly initialized encoder ($0.681\pm0.027$, paired split); only the top
three clear one seed sd. Any nondegenerate phase code has $\erank\ge 2$, so $\erank{=}1.0$ denotes
phase-circle collapse. $^\dagger$Trace-normalized whitening spans $7.0$--$43.3$ across
seeds. $\beta$-NLL follows \citet{seitzer2022betanll}.}
\label{tab:atlas}
\end{table}

\emph{Regularizers can preserve predictable dimensions; none can manufacture them.}
Every whitening variant suffers scale collapse ($0.14$--$0.26$ vs.\ $0.68$ for
point$+$SIGReg), correlation whitening inflates rank to $90.3$ by amplifying noise
(scoring $-0.054$ below an untrained encoder), and a classic EMA teacher collapses to
$\erank\ 1.2$ (single seed). Note that this linear probe (Table~\ref{tab:atlas}) reads $|z|$ alone, so it
tests representation scale rather than phase rank (Supp.~\S10). As a practical heuristic rather than
a law, energy score helps on phase-dynamics tasks while point$+$SIGReg wins on
marginal-feature tasks and ETTh1 forecasting (MSE $0.43$ vs.\ $0.52$ at horizon
$h{=}96$; TSB-AD-M uses point loss only; \S\ref{sec:experiments}).

\section{Experiments}\label{sec:experiments}

\begin{table*}[t]
\centering\small
\setlength{\tabcolsep}{4pt}
\begin{tabular}{@{}>{\raggedright\arraybackslash}p{0.18\textwidth}
                >{\raggedright\arraybackslash}p{0.31\textwidth}
                c
                >{\raggedright\arraybackslash}p{0.40\textwidth}@{}}
\toprule
Task & Datasets / Splits & Seeds & Baselines Compared \\
\midrule
Structural ladder & Multi-tone MVTS (unseen gen.\ seeds, $\tau\le 32$) & 5 & Damped ($\sigma\le 0$), free $e^{G\tau}$, identity, $\tau$-MLP \\
Signal-space readout & Multi-tone MVTS ($h$ up to $320$) & 3 & Per-horizon ridge, in-window ridge, unit-circle Hankel-DMD \\
Real forecasting & ETT (4 series, Informer/DLinear splits, stride-1) & 3 & Per-horizon DLinear, channel-indep.\ ridge, seasonal naive \\
18-system diagnostic & 18 ambient \& simulated MVTS (1500-step run) & 3 & Per-channel ridge, tuned reduced-rank VAR (best-of-two) \\
Irregular / clinical & Synth.\ density shift (1s); PhysioNet-2012 (80/20 set-a) & 1 / 3 & Interp.-to-grid; untrained enc., hand stats, SAPS-I, SOFA \\
Classification (parity) & UEA (8 datasets, official splits) & 3 & TS2Vec (identical probe), MiniRocket, fixed-DFT (1s) \\
Anomaly score (free) & TSB-AD-M (200 series, 1s); SMD ($\chi^2$ null) & 1 / 3 & First-diff., IForest, PCA, KMeansAD, EIF (85-series subset) \\
Spatial transplant & 2-D periodic Kolmogorov flow ($\le 4$ cell train) & 3 & Learned predictor, identity predictor \\
\bottomrule
\end{tabular}
\caption{Summary of evaluation tasks, datasets/splits, seed counts, and baselines.
Optimizer hyperparameters are fixed from synthetic validation with no per-benchmark or
per-arm tuning (canonical config in Table~\ref{tab:pipeline}; scaling screen uses batch
48 and 1500 steps; TSB-AD-M uses $W{=}16$, batch 128, 1000 steps; Supp.~\S16). Single-seed
checks (1s) are explicitly labeled throughout.}
\label{tab:baselines}
\end{table*}

\paragraph{Protocol and model selection.} Table~\ref{tab:baselines} summarizes all
benchmarks, splits, seed counts, and baselines (full per-seed tables in supplement),
covering ETT \citep{zhou2021informer}, UEA \citep{bagnall2018uea}, PhysioNet-2012
\citep{silva2012physionet}, TSB-AD-M \citep{tsbad2024}, and SMD
\citep{su2019omnianomaly}, with SAPS-I/SOFA \citep{legall1984saps,vincent1996sofa},
MiniRocket \citep{dempster2021minirocket}, and TS2Vec \citep{yue2022ts2vec}.
Canonical hyperparameters (Table~\ref{tab:pipeline}) are fixed once on synthetic
validation without per-arm tuning or checkpoint selection.

\paragraph{A structural ladder: what the unit circle buys.} Table~\ref{tab:ladder}
evaluates five predictors trained identically on multi-tone MVTS using
\emph{latent-space relative MSE} ($\sum\|\hat z - z\|^2 / \sum\|z\|^2$, so scale
cancels) on unseen generator seeds, with no per-arm tuning. The \emph{damped} rung
($\sigma\!\le\!0$, matching S4D/LRU and \citealp{mondal2024koopman}) is the matched
diagonal modulus-only control: identical parameterization, modes, and optimizer,
differing only in allowing pole modulus $<1$. It ties in range ($1.1\times$ at
$\tau{=}32$) and incurs $2.6\times$ higher error at $5\times$ and $4.9\times$ at
$10\times$ the training range (the same phase-over-damped ordering holds in signal
space, Supp.~\S5). The dense \emph{free generator} $e^{G\tau}$ composes exactly and
contains ours as a special case, but differs in parameter count, mode mixing, and
conditioning (already $2.0\times$ worse in range, rising to $6.1\times$ and
$10.6\times$); its gap reflects all those differences. The $\tau$-conditioned MLP
diverges out of range ($3.25 > 1$, $501\times$). Closed-form predictors compose to
float precision ($\sim 10^{-6}$), while the MLP disagrees by up to $180\%$.

\paragraph{Regime clustering and real-carrier delays.} Clustering windows by the
shift-invariant modulus $|z|$ recovers planted dynamical regimes (Adjusted Rand Index
$1.0$ vs.\ $0.06$ for the identity predictor, single seed). On three in-band real
waveforms (two ECG recordings and one traffic series) with planted fractional delays,
the closed-form phase readout reaches $0.002$--$0.07$ sample MAE, failing as predicted
on the out-of-band GHL industrial sensor ($4.6$ samples; Supp.~\S6).

\begin{table}[t]
\centering\small
\setlength{\tabcolsep}{3pt}
\begin{tabular}{@{}lcccc@{}}
\toprule
Predictor & $\tau{=}32$ & $\tau{=}64$ & $\tau{=}160$ & $\tau{=}320$ \\
\midrule
\textbf{phase (unitary)} & .0062(7) & .0059(2) & \textbf{.0064(2)} & \textbf{.0095(14)} \\
\midrule
\multicolumn{5}{@{}l}{\emph{ratio to phase, paired per seed: geo.\ mean\,[worst seed]}}\\
damped, $\sigma\!\le\!0$ & 1.1\,[1.1] & 1.3\,[1.2] & 2.6\,[2.5] & 4.9\,[4.5] \\
free generator $e^{G\tau}$ & 2.0\,[1.6] & 3.0\,[2.4] & 6.1\,[3.6] & 10.6\,[5.2] \\
identity & 11.9\,[7.7] & 32.8\,[20] & 44.4\,[26] & 23.7\,[18] \\
MLP, $\tau$-conditioned & 2.4\,[2.2] & 277\,[251] & 501\,[402] & 151\,[135] \\
\bottomrule
\end{tabular}
\caption{Predictor ladder on multi-tone MVTS (5 seeds, unseen generator seeds,
training $\tau\le 32$, identical config/steps under point loss, no per-arm tuning).
Error is latent-space relative MSE $\sum\|\hat z{-}z\|^2/\sum\|z\|^2$ ($1.0$ predicts
zero; sample sd on last digits in parentheses); lower rows show paired ratios.
Damped is the matched diagonal modulus control; identity matches \citet{koopmanjepa2026}.}
\label{tab:ladder}
\end{table}

\paragraph{Rank law on real data and sub-Rayleigh resolution.} On ETTh1, energy score
gives $\erank\ 2.3$ (diurnal mode), while point loss lifts it to $7.9$ and cuts MSE
from $0.52$ to $0.43$. On ICU vitals, widening windows from 24\,h to 48\,h lifts
$\erank$ from $3.0$--$3.8$ to $\approx 21$. Probing two close tones at $2.5$ beat
periods confirms Lemma~\ref{lem:dpss} behaviorally: PhaseJEPA resolves down to
$\Delta f = 0.15/W$ ($4$--$7\times$ below the Rayleigh limit, single seed per cell, without
being supplied the model order; many-window MUSIC with known order matches or beats it
at every noise level, Supp.~\S12).

\begin{figure}[t]
\centering
\includegraphics[width=\columnwidth]{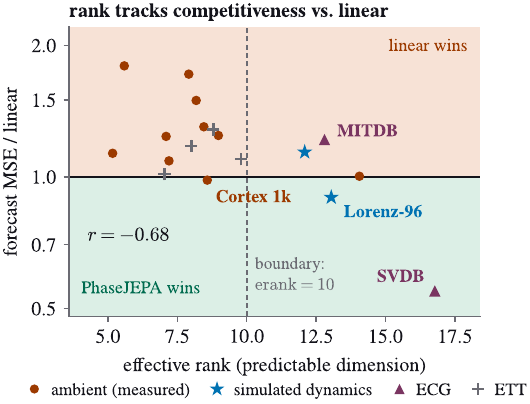}
\caption{Effective rank as a diagnostic of competitiveness against the stronger of two
linear baselines across 18 systems ($r=-0.68$ on log ratios, $p=0.002$; 3-seed means).
Dashed line marks the empirical $\erank{=}10$ boundary read off the screen (ETT added
afterward). Ambient systems are measured processes; simulated ones integrate known
equations (per-system table in Supp.~\S14).}
\label{fig:scaling}
\end{figure}

\paragraph{Effective rank as a scalability diagnostic.} Across 18 real and simulated
MVTS benchmarks (3 seeds, one shared 1500-step run for rank measurement and
evaluation), effective rank anti-correlates with forecast error relative to the
\emph{stronger} of per-channel ridge and tuned reduced-rank vector autoregression
(VAR; $r=-0.68$, $p=0.002$; Fig.~\ref{fig:scaling}). We treat $\erank$ as a
\emph{method-specific diagnostic} rather than an a-priori screen: the empirical
boundary $\erank\approx 10$ was read off the initial screen, with only the four ETT
series evaluated afterward (landing at $7$--$10$, where linear wins or ties all four).
Below $10$, linear baselines win 12 of 13 systems (geo-mean error ratio $1.25$); above
$10$, the geo-mean ratio drops to $0.93$ (PhaseJEPA wins 2 of 5 outright). Used as a
binary decision rule ($\erank > 10$), it picks the winning model on $14/18$ benchmarks,
short of always picking best-of-two linear ($15/18$), though it beats always picking
either single linear baseline alone (Supp.~\S14).

All \emph{measured ambient series} (finance, solar, electricity, traffic, and 1{,}000
cortical neurons; \citealp{stringer2019}) learn low-rank representations where linear
baselines prevail \citep{zeng2023dlinear,toner2024linear,huang2026linear}. Higher rank
emerges in deterministic dynamics (Kolmogorov $\erank\ 12$, Lorenz-96 $13$, ERA5 $14$)
and coherent ECG waveforms (SVDB $\erank\ 17$, cutting best-linear error by $45\%$;
MITDB $\erank\ 13$ beats univariate ridge by $11\%$ but trails VAR). Scaling mode
capacity $D$ follows the same split (single seed, MSE ratio to linear): larger $D$
barely aids Traffic ($1.35\to 1.23$) and plateaus on turbulence ($1.10$), but cuts
Lorenz-96 error monotonically to $2\times$ below linear ($3.35\to 0.50$).

\paragraph{Irregular sampling (free by-product).} The NUDFT encoder carries bounded
extrapolation (relative MSE $0.092$--$0.147$), frequency recovery (recall $0.75$), and
asynchronous lead--lag (sign $1.000$, MAE $0.027$) to irregular sets, degrading more
gently than interpolation-to-grid as density drops ($6.3\times$ vs.\ $10.8\times$ from
32 to 12 samples) but from a $1.3$--$2.2\times$ higher absolute error floor
(Supp.~\S7). On PhysioNet-2012 mortality (80/20 set-a split, 3 seeds), the multi-scale
density-equipped probe reaches AUROC $0.759\pm 0.010$ against $0.681\pm 0.027$ for an
untrained encoder (which already clears clinical scores SAPS-I $0.601$ and SOFA
$0.619$), while count-based hand statistics reach $0.829$ via informative missingness;
dropping density costs more ($0.730$--$0.737$) than further featurization adds
(Supp.~\S7--\S8).

\paragraph{Single-readout forecasting and signal-space controls.} On tones, one
in-window ridge readout stays flat to $2\times$ context length (MSE $0.012$;
persistence $4.56$). On ETT (3 seeds, Informer/DLinear splits, per-window centering),
one in-window readout queried across horizons beats per-horizon-retrained DLinear on
6 of 12 settings with win rate rising by horizon ($1/4, 2/4, 3/4$ at $h{=}96,192,336$),
while staying above specialized transformers \citep{nie2023patchtst} and trailing a
plain untuned per-horizon ridge on 11 of 12 (Supp.~\S9). In signal
space on tones (3 seeds, Supp.~\S5), per-horizon ridge leads ($0.0057$ vs.\ $0.0435$ at
$h{=}160$), whereas in-window ridge diverges out of range ($29.6$ at $h{=}320$ vs.\
$0.0418$); projecting Hankel-DMD onto the unit circle with zero learning stabilizes it
yet leaves it worse than mean prediction (MSE $2.17$ vs.\ $1.14$), showing learning
plus the unit-circle bias are both necessary.

\paragraph{Additional evaluations.}
\begin{itemize}
\item \textbf{Free anomaly score (TSB-AD-M, 200 series).} The zero-cost novelty score
  beats first-difference on phase-structured domains (VUS-PR,
  \citealp{paparrizos2022vus}: Medical $0.128$ vs.\ $0.080$, Sensor $0.129$ vs.\
  $0.071$) and trails on level shifts (Facility $0.107$ vs.\ $0.531$), with no
  rank-law link (partial $r=-0.03$); dedicated detectors score $1.8$--$3.0\times$
  higher on the 85-series subset (Supp.~\S13).
\item \textbf{2-D spatial transplant (Kolmogorov flow).} Replacing time with 2-D
  spatial translation (phase shift $k_xd_x{+}k_yd_y$ over wavevectors $(k_x,k_y)$ and
  shifts $(d_x,d_y)$) reproduces the extrapolation split: matching a learned predictor
  in range (relative MSE $0.0007$ vs.\ $0.0014$) while beating it by $\ge 148\times$
  on every seed at $4\times$ range ($0.005$ vs.\ $1.46$; Supp.~\S15).
\item \textbf{Classification parity (UEA, 8 datasets, 3 seeds).} Linear $|z|$ probes
  beat fixed-DFT on 5/8 datasets (single seed) and split $4$--$4$ with TS2Vec under an
  identical probe (no significant wins, two significant losses; supervised MiniRocket
  leads 6/8; Supp.~\S9).
\end{itemize}

\section{Scope and Limitations}\label{sec:limitations}

Because our predictor is a diagonal linear rotation, it cannot track nonlinear state
transitions \citep{merrill2024illusion}; any nonlinear dynamics must be captured by the
encoder. The unitary assumption
binds hardest on continuous spectra and time-varying frequencies: on linear frequency
sweeps (chirps), $|z|$-conditioned rotation trails an MLP at $2\times$ range (relative MSE $0.071$ vs.\
$0.031$) and the second-order variant diverges ($1.50$ at $\tau{=}320$); on
heterogeneous M4-hourly (414 series), mean absolute scaled error (MASE) is $4.21$
versus seasonal naive $1.30$ ($3.07$ when $|z|$-conditioned). Hand-crafted statistics
also remain stronger whenever task signal lies outside the predictable subspace
(informative missingness, level shifts). Finally, our structural ladder isolates the
unit-circle assumption within one architecture rather than claiming competitive
absolute accuracy against tuned external forecasters on real-world benchmarks.

\section{Conclusion}\label{sec:conclusion}

Replacing a JEPA's learned predictor with an explicit unitary spectral rotation turns
the predictor into an exact, compositional, continuous-horizon operator with a measured
applicability boundary. Under stationary spectral structure, the unit-circle constraint
alone separates reliable extrapolation from both decaying diagonal state-space controls
and unconstrained linear generators, while exact composition and closed-form readouts
follow directly from the algebra. Moment-matching $\|z\|^2$ on normal training data
yields a valid scaled $\chi^2_\nu$ test via the participation ratio
$\nu = (\mathrm{tr}\,M)^2/\mathrm{tr}(M^2)$ ($\nu = 8.0 \pm 0.0$ on 4-tone systems
vs.\ $192$ nominal coordinates). Across 18 real and simulated systems, effective rank
diagnoses where the learned representation is competitive with linear baselines and
where scaling encoder capacity stops helping, pointing to representation learning on
non-stationary and broadband dynamics as the primary bottleneck for future spectral
JEPAs.

\section*{Acknowledgments}
This research was supported by Aalborg University and Helix Lab in Denmark under the
Novo Nordisk Fonden through project grant number 224611.

\bibliography{references}

\clearpage
\section*{Technical Appendix (Supplementary Material)}
\setcounter{section}{0}
\setcounter{figure}{0}
\setcounter{table}{0}
\renewcommand{\thesection}{S\arabic{section}}
\renewcommand{\thefigure}{S\arabic{figure}}
\renewcommand{\thetable}{S\arabic{table}}

Proposition, lemma, and theorem numbering below matches the main paper. The data
model throughout is that of the main paper's Theory section:
$x_c(t) = \sum_{k=1}^{K} a_k \sin(2\pi f_k (t - \delta_c) + \theta_k) +
\varepsilon$, phases uniform, white noise variance $s^2$, encoder windows of span
$W$.

\section{Proofs}\label{app:proofs}

\paragraph{Proposition 1 (phase codes, noiseless limit), sketch.} In the noiseless
($s^2{=}0$), realizable limit with sub-Nyquist frequencies ($f_k$ within the admissible
bank $\le 0.2$ cycles/sample) and a marginal constraint excluding $E\equiv 0$, a
zero-loss encoder satisfies $E(x\text{ shifted by }\tau) = e^{i\Omega\tau}E(x)$
($\Omega{=}\mathrm{diag}(\omega)$) for every sampled gap $\tau$. Two incommensurate
gaps generate a dense subgroup of $\{e^{i\Omega t}\}_{t\in\R}$, so the relation holds
for all real shifts. The window process is a deterministic function of the phase-torus
state $u=(\theta_k+2\pi f_k t_0)_k\in\mathbb T^K$, hence $E$ factors through
$\mathbb T^K$; equivariance under torus translation forces $E$ into characters
$e^{i\langle m,u\rangle}$, each rotating at a single frequency $\langle m,2\pi f\rangle$
under the diagonal predictor. First-order characters ($m=e_k$) are the per-mode phase
codes $z_k\propto e^{i(\theta_k+2\pi f_k t_0)}$ with $\omega_k=\pm2\pi f_k$; higher-order
characters ($|m|>1$, integer combinations of tones) also attain zero prediction loss
but are deterministic products of first-order codes carrying no new predictive content.
Proposition 1 therefore does not prove frequency identifiability; that training under
SIGReg selects first-order codes ($\erank\approx 2K$, empirical frequency recovery) is
observed rather than derived. Similarly, $|z|$ is a maximal shift-invariant statistic
only when mode frequencies are rationally independent; under an integer relation
$\sum_k m_k f_k = 0$ (e.g.\ $\omega_2 = 2\omega_1$), phase couplings $\prod_k z_k^{m_k}$
(such as $\arg z_2 - 2\arg z_1$) are additional shift invariants not determined by $|z|$.
Gauge $e^{i\phi_k}$, permutation, and conjugation $z_k\!\mapsto\!\bar z_k$ are
symmetries of the loss. \hfill$\square$

\paragraph{Proposition 2 (collapse), sketch.} (a)
$|e^{(\sigma+i\omega)\tau}| = e^{\sigma\tau}\le1$ with equality at $\sigma=0$; the
unitary predictor is norm-preserving, so $\|P_\tau z\|=\|z\|$ and no shrinkage or
rank-drop \emph{inside} $P$ reduces $\|P_\tau z-z_{\rm tgt}\|$. (b) The map
$E\equiv 0$ attains zero prediction loss for any $\omega$, so the prediction term alone
does not exclude encoder collapse; a marginal constraint pinning the embedding
distribution to full-rank isotropy at fixed scale removes it and, by
\citet{balestriero2025lejepa}, is minimized only by non-degenerate $E$. Empirically
the unregularized failure is \emph{scale} collapse ($\overline{|z|}\!\to\!0$) at high
residual rank, invisible to rank-only metrics. \hfill$\square$

\paragraph{Lemma 1 (entropy formula), proof.} With
$z_k=\rho_k e^{i(\theta_k+\omega_k t_0)}$, $\theta_k\!\sim\!U[0,2\pi)$ independent of
$\rho_k$: $\mathbb E[z_k]=\mathbb E[\rho_k]\mathbb E[e^{i\theta_k}]=0$;
$\mathbb E[z_k\bar z_j]=\delta_{kj}\mathbb E[\rho_k^2]$; and
$\mathbb E[z_k z_j]=0$ including $k=j$ since $\mathbb E[e^{2i\theta_k}]=0$. Thus the
realified covariance is block-diagonal with each mode contributing two equal
eigenvalues $\mathbb E[\rho_k^2]/2$; per-channel delays $z_{c,k}=e^{-i\omega_k\delta_c}z_k$
leave it unchanged ($|e^{-i\omega_k\delta_c}|{=}1$, and the phase average already zeroes
cross-modes), so pooling channels preserves the rank. Effective rank $\exp H(p)$ over the normalized
eigenvalues $p$ gives $2\exp H(q)$ with $q_k\propto\mathbb E[\rho_k^2]$, where the
index $k$ runs over \emph{sources}, not over latent coordinates: two coordinates
locked to a single frequency are perfectly correlated and contribute one plane, not
two. Equal energies yield $2K$. \hfill$\square$

\paragraph{Finite-batch calibration of $\erank$ and the $13.7$ plateau.}
The synthetic generator redraws amplitudes i.i.d.\ per window \emph{and} per mode from
one law ($a \sim U[0.5,1.5]$, \texttt{phasejepa/synthetic.py}), so $\mathbb E[\rho_k^2]$
is identical across modes, $q$ is uniform, and Lemma~1 predicts exactly $2K = 16$ at
$K{=}8$ (confirmed by a $4\times 10^5$-draw Monte Carlo returning $16.000$).

The measured gap between $13.7$ and $14$ is a finite-batch estimator effect. Plug-in
effective rank is biased low at finite batch size: evaluated identically to training
(batch $256$, three channels, $32$ complex modes;
\texttt{experiments/week9\_erank\_calibration.py}), ideal equal-energy codes with $m$
populated sources read $3.99$ at $m{=}2$, $7.96$ at $m{=}4$, $13.88$ at $m{=}7$, and
$15.85$ at $m{=}8$, converging to $2m$ as batch size grows ($13.97$ and $15.96$ at
batch $1024$). An observed $13.7$ therefore indicates \emph{seven} populated sources
out of the eight resolvable ones. Why the eighth mode remains unpopulated on this grid
(optimization budget or the equilibrium between prediction and SIGReg) is left as an
open discrepancy.

\paragraph{Lemma 2 (Dirichlet--Gram threshold), derivation.} For two unit
exponentials at $f,f+\Delta f$ over $t=0..W-1$ the Gram off-diagonal is the Dirichlet
kernel $D_W(\Delta f)=\sin(\pi\Delta f W)/\sin(\pi\Delta f)$, giving smallest
eigenvalue $\lambda_{\min}=W-|D_W|\approx W(\pi\Delta f W)^2/6$ for
$\pi\Delta f W\!\ll\!1$. Least-squares separation from one noisy window has
per-component variance $V\approx 12 s^2/(W(\pi\Delta f W)^2)\propto1/\lambda_{\min}$;
entering both $z_{\rm ctx}$ and $z_{\rm tgt}$, the separated-code prediction floor is
$\approx2V$. Merging costs the beat drift
$\approx \mathcal{E}\min(2,(\pi\Delta f\,\tau_{\max})^2)$. Equating the two in the
pre-saturation regime gives the general threshold
$(\Delta f W)^\ast \approx (24/\pi^4)^{1/4}\big(s^2 W / (\mathcal{E}\tau_{\max}^2)\big)^{1/4}$.
When $\tau_{\max}=\gamma W$ (fixed gap-to-window ratio $\gamma$), this simplifies to
$[24/(\pi^4\gamma^2)]^{1/4}(s^2/(\mathcal{E} W))^{1/4}$, an SNR-dependent threshold
with a $-1/4$ power of window-integrated SNR (the $O(1)$ constant is
convention-dependent; the $-1/4$ exponent is the tested scaling). The remaining step
from this statistical bound to the learned model we state as an explicit hypothesis.
\textbf{Assumption (encoder efficiency).} The trained encoder attains the
Cram\'er--Rao scaling $\propto1/\lambda_{\min}$ of the optimal separator, and the
energy score prices predictive spread linearly. Two points bound its reach. (i) The
Cram\'er--Rao rate is \emph{attained} by the least-squares separator (efficient under
Gaussian noise), so the assumption concerns only whether training reaches this optimum,
not whether an efficient estimator exists. (ii) It is load-bearing only near the
threshold: for tones separated above the classical Rayleigh limit, $\lambda_{\min}\approx
W$ and every component is recovered, so the rank formula follows from Prop.~1 and Lemma~1
alone; the assumption bridges only the sub-Rayleigh regime, which the super-resolution
experiment tests behaviorally. \hfill$\square$

\paragraph{Scope of Proposition 3 and Observation 1.} The rank analysis separates two
proved structural statements (Proposition~3) from one empirical regularity
(Observation~1): (a) the entropy formula for the effective rank of a populated phase
code (Lemma~1, with $q$ indexing sources); (b) a first-order noise-perturbation
expansion; and (c) the empirical observation that trained encoders populate up to the
resolvable set.

\emph{Clause (b) (first-order noise perturbation).} Exact noise invariance does not
hold globally. Write $V$ for the per-component estimation variance of Lemma~2,
$\lambda$ for the mean signal eigenvalue, $S$ for the populated set, and $D$ for the
number of complex modes. Perturbing the covariance by an isotropic noise floor and
expanding the eigenvalue entropy gives
\[
\erank = 2|S| + (2D - 2|S|)\,\frac{V}{\lambda}
   \Big(1 + \ln\frac{\lambda}{V}\Big)
   + O\!\Big(\big(\tfrac{V}{\lambda}\big)^{2}\ln\tfrac{\lambda}{V}\Big).
\]
Rank is therefore invariant to leading order inside the regime
$s^2 \ll \lambda\,\lambda_{\min}/(2D)$. Outside that window, two mechanisms act in
opposite directions: the noise floor lifts the $2D - 2|S|$ unpopulated directions and
drives $\erank$ \emph{upward}, while loss of resolution merges sources and drives it
\emph{downward}. The noise sweep therefore reports well-separated and near-threshold
grids separately.

\emph{Why Clause (c) is stated as an observation.} Three technical gaps prevent a
general theorem. First, Lemma~2 compares the loss \emph{value} attained by two
designated codes (separated versus merged) rather than lower-bounding loss over all
encoders. Second, Proposition~1 assumes every pair of tones is resolvable. Third, a
trained network equilibrates between prediction loss and SIGReg rather than minimizing
either alone (for example, correlation whitening in the failure atlas equilibrates at
$\erank\ 60.9$ out of $64$ on synthetic tones with far fewer resolvable dimensions).
Accordingly, the main paper pairs the proved phase-code identity (Proposition~3) with
the empirical regularity across eighteen systems (Observation~1).

\section{Lead--Lag Recovery}\label{app:leadlag}

\begin{figure}[t]
\centering
\includegraphics[width=0.92\columnwidth]{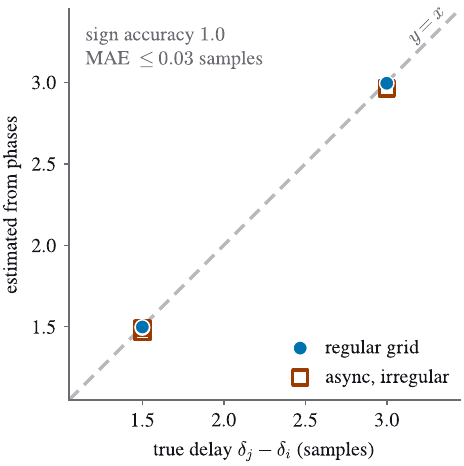}
\caption{Lead--lag from relative phase. Cross-channel delays recovered from
$\arg(z_i\bar z_j)/\omega$ match planted values on regular grids and, with larger error,
on asynchronously sampled channels. Both arms plotted are seed $0$ under the point loss
(delay MAE $0.0050$ and $0.027$ samples). Aggregated over 5 seeds the regular-grid delay
MAE is $0.0019 \pm 0.0006$ under the energy score and $0.0054 \pm 0.0033$ under the
point loss ($95\%$ CI with $t_{0.975,4}$); the asynchronous arm is single-seed. Sign
accuracy is $1.000$ in every run.}
\label{fig:leadlag}
\end{figure}

Fig.~\ref{fig:leadlag} shows the lead--lag readout referenced in the main paper's
Experiments section: cross-channel delays estimated from relative phases,
$\arg(z_i\bar z_j)/\omega$, on regular grids and on asynchronously, irregularly
sampled channels.

\section{Does the Predictor Compose?}\label{app:composition}

The paper's motivating claim is that a learned predictor does not compose, so it
cannot be chained to reach a horizon it was never trained on. Table~\ref{tab:compose}
measures it on the four predictors of the ladder, trained identically:
$\|P_{\tau_2}(P_{\tau_1} z) - P_{\tau_1+\tau_2} z\| / \|P_{\tau_1+\tau_2} z\|$,
3 seeds, training gaps $\tau \le 32$.

For the unitary phase predictor and the free matrix generator the quantity is zero by
construction, since both are one-parameter semigroups with $e^{A\tau_1}e^{A\tau_2} =
e^{A(\tau_1+\tau_2)}$, so the measurement is a floating-point check that the
implementation realizes the algebra, and it comes out at $10^{-7}$--$10^{-6}$. The identity
predictor composes trivially and, per the ladder, predicts nothing. The learned MLP
has no such guarantee and acquires none: chaining two $32$-sample gaps disagrees with
a single $64$-sample gap by $180\%$. Composition is not by itself a virtue. The
point is that the phase predictor gets exact composition \emph{and} the best
extrapolation, whereas the MLP buys in-range flexibility by giving up the algebra.

\begin{table}[t]
\centering\small
\setlength{\tabcolsep}{3pt}
\begin{tabular}{@{}lcccccc@{}}
\toprule
Predictor & $8{+}8$ & $16{+}16$ & $16{+}32$ & $32{+}32$ & $64{+}64$ & $80{+}80$ \\
\midrule
\textbf{phase} & 9e-8 & 7e-8 & 3e-7 & 7e-8 & 9e-8 & 7e-8 \\
free gen. & 2e-7 & 2e-7 & 1e-6 & 2e-7 & 2e-7 & 2e-7 \\
identity & 0 & 0 & 0 & 0 & 0 & 0 \\
MLP & 0.06 & 0.10 & 1.6 & 1.8 & 0.95 & 0.77 \\
\bottomrule
\end{tabular}
\caption{Composition error by gap pair $\tau_1{+}\tau_2$ (3-seed means). The closed-form
predictors compose to floating-point precision at every pair, in and out of the
training range; the learned predictor does not compose at all.}
\label{tab:compose}
\end{table}

\section{The Structural Ladder}\label{app:ladder}

The main paper's Table~4 reports the ladder as paired ratios. Table~\ref{tab:ladder-abs}
gives the absolute numbers behind them (\texttt{experiments/week9\_damping\_ladder.py},
\texttt{runs/week9\_damping\_ladder}, 5 seeds, training gaps $\tau\in[1,32]$, all five
arms trained identically under the point loss with the same encoder, the same
optimizer and the same data). The ladder exists to answer a specific question:
\emph{which} property of the predictor is doing the work.

\paragraph{What each rung isolates.} The \textbf{damped} rung,
$\mathrm{diag}(e^{(\sigma+i\omega)\tau})$ with $\sigma\le0$, is the matched diagonal
modulus-only control: identical parameterization, mode count, and optimizer, differing
from PhaseJEPA only in allowing pole modulus $<1$ (matching the parameterization of
S4D \citep{gu2022s4d}, LRU \citep{orvieto2023lru}, and \citealp{mondal2024koopman}).
It is nearly indistinguishable from ours in range ($1.0\times$ at $\tau{=}16$,
$1.1\times$ at $\tau{=}32$) while incurring $2.6\times$ higher error at $\tau{=}160$
and $4.9\times$ at $\tau{=}320$ (worst seed $2.5$ and $4.5$). The dense \textbf{free
generator} $e^{G\tau}$ with unconstrained real matrix $G$ is linear, composes exactly
as a one-parameter semigroup (Table~\ref{tab:compose}), and contains the phase
predictor as a special case, while also differing in parameter count, mode mixing, and
conditioning (already $2.0\times$ worse in range, rising to $6.1\times$ at $\tau{=}160$
and $10.6\times$ at $\tau{=}320$; worst seed $3.6$ and $5.2$). The \textbf{identity}
rung is the setting of \citet{koopmanjepa2026}, and the \textbf{MLP} rung is the
unconstrained learned predictor of the temporal-JEPA literature.

\paragraph{The $500\times$ number, read honestly.} At $\tau{=}160$ the MLP's relative
MSE is $3.245 \pm 0.41$. Relative MSE is normalized so that $1.0$ is the error of
predicting zero, so the MLP is not merely worse than us, it has \emph{diverged}: it is
three times worse than emitting the zero signal. A ratio against a diverged model
measures how badly the baseline broke, not how much structure bought. We keep the
number because it is what the ladder table shows, while treating the matched damped
control ($2.6\times$ / $4.9\times$) as the clean isolation of the unit-circle modulus
constraint and the dense free generator ($6.1\times$ / $10.6\times$) as the
unconstrained compositional-linear reference.

\begin{table}[t]
\centering\small
\setlength{\tabcolsep}{2.5pt}
\begin{tabular}{@{}lccccc@{}}
\toprule
Predictor & $\tau{=}16$ & $\tau{=}32$ & $\tau{=}64$ & $\tau{=}160$ & $\tau{=}320$ \\
\midrule
\multicolumn{6}{@{}l}{\emph{absolute relative MSE, mean (sample sd), 5 seeds}}\\
\textbf{phase} & .0058(5) & .0062(7) & .0059(2) & .0064(2) & .0095(14) \\
damped & .0059(6) & .0066(8) & .0076(5) & .0167(10) & .0463(29) \\
free gen. & .0095(7) & .0122(25) & .0187(58) & .042(19) & .109(52) \\
identity & .034(4) & .075(18) & .202(59) & .299(91) & .232(73) \\
MLP & .0114(13) & .0150(30) & 1.65(20) & 3.25(41) & 1.42(12) \\
\midrule
\multicolumn{6}{@{}l}{\emph{ratio to phase, paired per seed: geo.\ mean [worst seed]}}\\
damped & 1.0\,[1.0] & 1.1\,[1.1] & 1.3\,[1.2] & 2.6\,[2.5] & 4.9\,[4.5] \\
free gen. & 1.6\,[1.4] & 2.0\,[1.6] & 3.0\,[2.4] & 6.1\,[3.6] & 10.6\,[5.2] \\
identity & 5.8\,[4.5] & 11.9\,[7.7] & 32.8\,[20] & 44.4\,[26] & 23.7\,[18] \\
MLP & 2.0\,[1.7] & 2.4\,[2.2] & 277\,[251] & 501\,[402] & 151\,[135] \\
\bottomrule
\end{tabular}
\caption{The predictor ladder in full (multi-tone MVTS; training gaps
$\tau\in[1,32]$, so every column from $\tau{=}64$ on is extrapolation). Relative MSE is
normalized so that $1.0$ is the error of predicting zero; the MLP is above $1.0$ from
$\tau{=}64$ onward. Ratios are computed per seed and then aggregated, so they are
paired and the bracketed worst seed bounds the claim. Latent statistics at the end of
training are $\erank\ 7.9$ / scale $0.95$ for phase and damped, $9.7$ / $1.23$ for the
free generator, $4.1$ / $1.15$ for identity and $4.4$ / $1.28$ for the MLP.}
\label{tab:ladder-abs}
\end{table}

\section{Signal-Space Controls for the Single Readout}\label{app:signal-ladder}

The forecast claim in the main paper is not that PhaseJEPA forecasts better than a
linear model. It is that \emph{one} readout, fit on in-window pairs only, reaches
horizons it was never supervised at. Table~\ref{tab:signal-ladder} prices that claim in
signal space on the multi-tone data, where every method is scored on the same held-out
windows with the same normalization
(\texttt{experiments/week9\_signal\_ladder.py} and
\texttt{experiments/week9\_ridge\_control.py}, 3 seeds).

\paragraph{The per-horizon ridge beats us, and we report it.} Given supervision at
every horizon, a ridge refit per horizon reaches $0.0057$ at $h{=}160$ against our
$0.0435$, roughly $7.6\times$ better, and it is flat across all seven horizons. On this
data, if you are allowed to fit a model at the horizon you intend to query, you should.
That is the honest top line and nothing in the paper contradicts it.

\paragraph{Given our information budget, linear collapses.} The matched control is
\texttt{ridge\_inwindow}: a single linear map, fit on in-window pairs only, exactly the
supervision PhaseJEPA's readout gets, then queried at the same continuous horizons. It
is at $1.01$ at $h{=}32$ and blows up to $29.6$ at $h{=}320$, against our $0.0418$.
The two ridges therefore \emph{bracket} us, and the interesting quantity is neither
ratio on its own but the gap between them: it is the price of per-horizon supervision,
and PhaseJEPA recovers most of it without paying it.

\paragraph{Caveat: the in-window ridge is a weak design.} We flag this rather than
bank the ratio. \texttt{ridge\_inwindow} scores above $1.0$ even \emph{inside} the
training range ($1.10$, $1.06$, $1.01$ at $h=4,8,16$), which a competent in-range
forecaster should not do. The reason is structural: it is a single linear map whose
only horizon information is an additive feature of the query offset, and such a map
cannot express a \emph{query-dependent transform of the context}, which is precisely
what $r(P_h z)$ is. So the row should be read as showing that the naive way to spend
our information budget linearly does not work, not as a tuned linear opponent.

\paragraph{The constraint is necessary, not sufficient.} Hankel-DMD is the classical
method that most resembles what we do: fit a linear operator to delay embeddings and
power it up. Unconstrained, it diverges, from $32.4$ at $h{=}32$ to
$6.2\times10^{6}$ at $h{=}64$ and $3.2\times10^{51}$ at $h{=}320$, because eigenvalues
of modulus slightly above one are raised to a large power. Projecting those eigenvalues
onto the unit circle, which is our inductive bias applied with \emph{zero} learning,
removes the divergence completely: the row is flat at $2.1$--$2.6$ across all seven
horizons. But flat and useless: $2.17$ at $h{=}160$ is worse than predicting the mean
($1.14$). The unit circle is therefore doing exactly what we claim structurally, namely
guaranteeing bounded extrapolation, and just as clearly it is not sufficient on its
own. It has to be learned jointly with an encoder that puts the data into coordinates
where a rotation is the right dynamics.

\begin{table}[t]
\centering\small
\setlength{\tabcolsep}{3pt}
\begin{tabular}{@{}lcccc@{}}
\toprule
Method & $h{=}32$ & $h{=}64$ & $h{=}160$ & $h{=}320$ \\
\midrule
ridge, per horizon & 0.0059 & 0.0057 & \textbf{0.0057} & \textbf{0.0062} \\
\midrule
\textbf{PhaseJEPA (phase)} & 0.0217 & 0.0269 & 0.0435 & 0.0418 \\
PhaseJEPA (damped) & 0.0232 & 0.0321 & 0.0806 & 0.1111 \\
\midrule
ridge, in-window only & 1.014 & 1.179 & 7.244 & 29.56 \\
Hankel-DMD, unit circle & 2.127 & 2.278 & 2.169 & 2.226 \\
Hankel-DMD & 32.4 & 6.2e6 & 2.7e23 & 3.2e51 \\
predict the mean & 0.952 & 1.046 & 1.136 & 1.096 \\
persistence & 2.768 & 1.224 & 1.446 & 1.340 \\
\bottomrule
\end{tabular}
\caption{Signal-space forecasting on multi-tone MVTS (relative MSE, $1.0$ is the error
of predicting zero; 3-seed means). Only the top row is refit at each horizon; every
other row is fit once. The two ridge rows bracket PhaseJEPA and the claim is the
supervision asymmetry between them, not the raw ratio to either.}
\label{tab:signal-ladder}
\end{table}

\section{Lead--Lag on Real Waveforms}\label{app:leadlag-real}

The lead--lag numbers in the main paper come from synthetic tones, where the signal is
a sum of sinusoids by construction, which is exactly the model the phase readout
assumes. To
test it where that assumption does not hold, we keep the \emph{signal} real and plant
only the \emph{delays}: one real channel (ECG from MITDB and SVDB, road-traffic
occupancy, a GHL industrial sensor) is resampled at six fractional offsets via the
Fourier shift theorem, giving broadband, non-stationary carriers with exact ground
truth.

Modes are combined as the readout's coherence weighting prescribes, by maximizing
$\mathrm{Re}\sum_k S_k e^{-i\omega_k d}$ over $d$, where $S_k$ is the cross-spectrum
$z_{i,k}\bar z_{j,k}$ averaged over windows. (Averaging the per-mode delays
$\arg S_k/\omega_k$ instead, which is what the per-mode formula reads literally,
divides phase noise by a small $\omega$ at the low end and is much worse on broadband
signals, which is an estimator detail rather than a property of the representation.)

\paragraph{Baseline selection for fractional delays.} Integer-lag cross-correlation
argmax returns $0.2867 \pm 0.0000$ across MITDB, SVDB, and traffic because it hits the
arithmetic quantization floor $\frac{1}{15}\sum|\delta - \mathrm{round}(\delta)|$ over
the fifteen planted fractional pairs rather than measuring representation accuracy; we
include it in Table~\ref{tab:leadlag-real} only as a quantization reference and
evaluate against continuous sub-sample baselines
(\texttt{experiments/week9\_leadlag\_baselines.py}).

\paragraph{Two of the new baselines are oracles, by construction.} This benchmark
plants its delays with the Fourier shift theorem: \texttt{week8\_leadlag\_planted.py}
(lines 39--42) multiplies the spectrum by $e^{-2\pi i f d}$. A cross-spectral
phase-slope estimator inverts exactly that operation in closed form, and we confirmed
that it recovers the planted delay to nine decimal places on isolated pairs (for
$d=3.7$, $-2.3$, $0.4$, $8.9$ it returns $3.699999$, $-2.299999$, $0.400000$,
$8.899997$). Configured GCC-PHAT, which is the same phase slope with a whitening
weight and a band restriction matched to the planting band, is the same estimator with
extra steps. Both are therefore \emph{oracles} for this experiment rather than
baselines, and their sub-$0.01$ scores say nothing about which representation is
better. The honest conclusion is a negative one about the benchmark: because the delay
is planted as a pure phase ramp, this experiment \emph{cannot} discriminate among
phase-based estimators, and we do not claim that it does.

\paragraph{What can be claimed.} The only genuinely non-oracle opponent left is
parabolic interpolation of the cross-correlation peak, the standard sub-sample
refinement. Against it PhaseJEPA wins on two carriers (SVDB $3.1\times$, traffic
$19.6\times$) and loses on two (MITDB $16\times$, GHL $6.8\times$). So the claim is
not accuracy leadership. It is that a delay estimate, accurate to hundredths of a
sample on in-band carriers, \emph{falls out of a representation trained for something
else entirely}, at zero marginal cost and with no delay supervision, and lands in the
same range as a purpose-built sub-sample cross-correlation estimator. Sign accuracy is
$1.000$ on all three in-band carriers and $0.533$ on GHL.

\paragraph{The screen predicts the failure.} GHL is a clean failure and a predicted
one: $98.8\%$ of its energy lies \emph{below} the learned frequency bank
($f<0.005$ cycles/sample; it is drift, not oscillation), so there is no represented
frequency at which a phase difference could encode the delay, and the readout is off by
$4.6$ samples. The in-band energy fraction is a periodogram away and costs nothing, so
this failure is detectable before any training. Note that the classical estimators do
\emph{not} fail there, which is the point: the screen is a statement about our model
class, not about the difficulty of the signal.

\begin{table}[t]
\centering\small
\setlength{\tabcolsep}{3pt}
\begin{tabular}{@{}lccccc@{}}
\toprule
Carrier & in-band & PhaseJEPA & xcorr & xcorr & phase \\
        &         &           & (int) & (parab.) & slope$^\ast$ \\
\midrule
MITDB (ECG)   & 0.79 & 0.0669 & 0.2867 & \textbf{0.0041} & 0.0005 \\
SVDB (ECG)    & 0.88 & \textbf{0.0129} & 0.2867 & 0.0403 & 0.0002 \\
traffic       & 0.86 & \textbf{0.0016} & 0.2867 & 0.0313 & 0.0002 \\
GHL (sensor)  & 0.01 & 4.5933 & 0.5133 & \textbf{0.6780} & 0.0031 \\
\bottomrule
\end{tabular}
\caption{Delay recovery on real waveforms with planted fractional delays (MAE in
samples, 15 channel pairs, 3 seeds). ``in-band'' is the fraction of carrier energy
inside the model's frequency bank. The integer-lag cross-correlation column is shown
only as the quantization floor reference (see text); bold marks the better of PhaseJEPA
and the parabolic refinement, the only non-oracle pair here. $^\ast$Phase slope is the analytic
inverse of how the delays were planted and is an oracle; band-configured GCC-PHAT is
the same estimator and scores $0.0028$, $0.0083$, $0.0086$, $0.0089$. Untuned GCC-PHAT,
without the band restriction, scores $\approx 0.079$ on all four.}
\label{tab:leadlag-real}
\end{table}

\section{Irregular Sampling and PhysioNet}\label{app:irregular}

\begin{figure*}[t]
\centering
\includegraphics[width=0.90\textwidth]{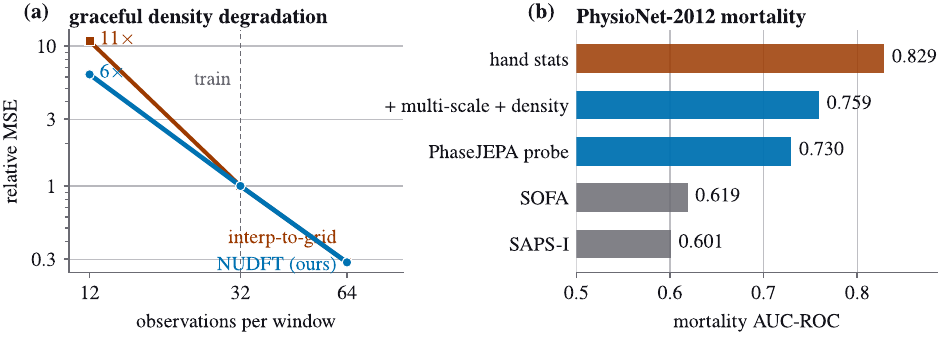}
\caption{Irregular observations, no imputation. (a) The NUDFT set encoder
degrades more gently than interpolation-to-grid as sampling density drops below the
training density. \emph{Each curve is normalized to its own value at the training
density of $32$ observations}, so both pass through $1.0$ there and the panel
compares degradation slopes, not error levels; in absolute relative MSE the set
encoder is above the grid baseline at all three densities (text). (b) On
PhysioNet-2012 \citep{silva2012physionet}, the label-free
$|z|$ probe scores above SAPS-I and SOFA \citep{legall1984saps,vincent1996sofa}, but so
does an untrained encoder (Table~\ref{tab:pn-untrained}), so the meaningful floor is
the untrained one; count-based hand statistics win via informative missingness.}
\label{fig:irregular}
\end{figure*}

The NUDFT set encoder consumes asynchronously sampled observation sets directly,
without interpolation or imputation. Fig.~\ref{fig:irregular} reports both the
sampling-density stress test and the label-free PhysioNet-2012 mortality probe
referenced in the main paper.

\paragraph{The density stress test, in absolute terms.} The claim we make for the set
encoder is about the \emph{slope} of degradation and not about its level, and since
the figure plots normalized curves we give the raw numbers here. Both models are
trained at $32$ observations per window and evaluated at $12$, $32$ and $64$;
relative MSE at $\tau{=}16$ is $0.607 / 0.0969 / 0.0275$ for the NUDFT set encoder
against $0.480 / 0.0443 / 0.0126$ for interpolation-to-grid. The set encoder is
\emph{worse in absolute error at every density we tested}, by roughly $1.3\times$ at
$12$ observations and $2.2\times$ at both $32$ and $64$. What it does better is hold
its shape: falling from the training density of $32$ down to $12$ costs it
$6.3\times$ against the grid model's $10.8\times$, and from $64$ down to $12$,
$22\times$ against $38\times$. The pre-registered check for this experiment recorded
a failure (\texttt{runs/week2\_irregular\_v2/verdicts.json}, \texttt{"pass": false}),
because it was written to test absolute parity, and the honest reading is the narrow
one: consuming observation sets directly buys a gentler response to density shift, at
a higher error floor than resampling onto a grid. Panel~(a) of
Fig.~\ref{fig:irregular} normalizes each curve to its own value at the training
density, so it shows the slope and not the level.

\paragraph{Does a richer encoder input close the missingness gap?}
The residual gap between the spectral probe and count-based hand statistics is
informative missingness. Table~\ref{tab:pn-density} tests whether input-side
featurization closes it: single-scale (24\,h) and multi-scale (12/24/48\,h)
windows, each with and without per-channel density inputs to the encoder
(SIGReg-point recipe, 3 seeds). Density inputs give a consistent
but bounded lift ($\approx +0.02$ AUC): the two configurations without density inputs
sit at $0.730$ (single-scale) and $0.737$ (multi-scale), whereas the three
density-equipped configurations cluster tightly within $0.01$ at $0.753$, $0.759$, and
$0.762$, still well below count-based hand statistics ($0.829$). Concatenating the hand
statistics onto the high-dimensional probe features does not recover their standalone
accuracy either ($0.762$ vs.\ $0.829$; the count signal is drowned in the wide spectral
feature vector), so the count-based signal needs its own feature route, as the main
paper states.

\paragraph{What the three seeds vary, and what the split is.} Two points about this
table that a reader would otherwise misread. First, the protocol is a random $80/20$
patient split of PhysioNet-2012 \emph{set-a} only, not the official set-a train /
set-b / set-c evaluation split, so these numbers are not comparable to the
challenge leaderboard. Second, the seed resamples the train/test split itself and
not merely training, which is why SAPS-I and SOFA carry a standard deviation at all:
they are fixed clinical scores with nothing to train, and their spread is entirely
test-set variation. The same variation is inside every other row, so the $\pm$
values here are wider than a training-only seed sweep would give, and the row-to-row
differences are more correlated across seeds than independent runs would be.

\begin{table}[t]
\centering\small
\setlength{\tabcolsep}{4pt}
\begin{tabular}{@{}lcc@{}}
\toprule
Configuration & AUC-ROC & AUC-PR \\
\midrule
single-scale (24\,h) & $0.730 \pm 0.005$ & $0.334 \pm 0.013$ \\
\;\;$+$ density inputs & $0.753 \pm 0.016$ & $0.360 \pm 0.028$ \\
multi-scale (12/24/48\,h) & $0.737 \pm 0.028$ & $0.354 \pm 0.018$ \\
\;\;$+$ density inputs & $0.759 \pm 0.010$ & $0.366 \pm 0.020$ \\
\;\;$+$ hand-stat concat & $0.762 \pm 0.009$ & $0.370 \pm 0.019$ \\
\midrule
hand stats [count, mean, last] & $0.829 \pm 0.005$ & $0.489 \pm 0.040$ \\
\textbf{untrained encoder} & $0.681 \pm 0.027$ & n/a \\
SAPS-I & $0.601 \pm 0.004$ & $0.224 \pm 0.027$ \\
SOFA & $0.619 \pm 0.015$ & $0.271 \pm 0.018$ \\
\bottomrule
\end{tabular}
\caption{PhysioNet-2012 mortality, label-free probes. Random $80/20$ patient split of
set-a; mean $\pm$ population sd (\texttt{ddof}$=$\texttt{0}, except the untrained-encoder
floor, quoted at \texttt{ddof}$=$\texttt{1} since it is used as a threshold) over 3
seeds, where the seed
resamples the split as well as training, so the untrained SAPS-I and SOFA scores
carry a spread too. The three density-equipped configurations cluster at
$\approx 0.76$; the two without density inputs sit clearly below (text). The untrained-encoder row is the
control of \S\ref{app:pn-untrained} and is the floor that matters.}
\label{tab:pn-density}
\end{table}

\section{The Untrained-Encoder Control}\label{app:pn-untrained}

The PhysioNet probe is a linear classifier on features extracted from the encoder. A
randomly initialized convolutional encoder is already a random nonlinear feature map,
and random features are a strong baseline. So the comparison that licenses any claim
about \emph{learning} on this task is not against SAPS-I or SOFA but against our own
architecture at zero training steps. We ran exactly that
(\texttt{experiments/week9\_untrained\_control.py},
\texttt{runs/week9\_untrained\_control}): \texttt{build\_model} with the same
configuration, no optimizer steps at all, the identical feature extraction and the
identical probe on the identical split, 3 seeds.

\paragraph{The floor is high.} The untrained encoder reaches AUROC
$0.6806 \pm 0.0268$ (per seed $0.6534$, $0.7069$, $0.6814$), already above
SAPS-I ($0.601$) and SOFA ($0.619$). Clearing clinical severity scores therefore does
not demonstrate training gain, because random features from the untrained architecture
clear the same bar. Hand statistics remain far above every neural probe at
$0.8290 \pm 0.0056$ on the same seeds.

\paragraph{Grading the atlas against the floor.} Table~\ref{tab:pn-untrained} repeats
the nine atlas recipes (\texttt{runs/week9\_atlas\_probe}, 3 seeds, paired on the same
splits) as deltas against that floor. Two of the nine score at or below the untrained
mean, and six of the nine fail to clear it by more than one seed standard deviation
($0.0268$). Only point$+$SIGReg, SIGReg-heavy and NLL$+$density clear it by a margin
worth discussing, and only the first two clear it by more than $0.04$.

\paragraph{The energy score does not clear the floor.} On this mortality probe, the
energy-score recipe scores $0.683$ against the untrained encoder's $0.681$ (a delta of
$+0.002$, well inside the seed spread and statistically indistinguishable from random
initialization). Two explanations are consistent with the data and cannot be separated
here: either phase-dynamics training does not produce linearly decodable mortality
features in $|z|$, or, as \S\ref{app:atlas-seeds} discusses, a magnitude-only probe
cannot resolve phase-geometry differences. Under either interpretation, the failure
atlas characterizes latent collapse geometry rather than downstream clinical utility.

\begin{table}[t]
\centering\small
\setlength{\tabcolsep}{4pt}
\begin{tabular}{@{}lcc@{}}
\toprule
Recipe & AUROC & $\Delta$ vs.\ untrained \\
\midrule
\textbf{untrained encoder} & 0.681 & n/a \\
\midrule
point $+$ SIGReg & 0.742 & $+0.062$ \\
SIGReg heavy & 0.728 & $+0.048$ \\
NLL $+$ whiten $+$ density & 0.720 & $+0.040$ \\
NLL $+$ whiten & 0.697 & $+0.016$ \\
$\beta$-NLL $+$ whiten & 0.685 & $+0.005$ \\
energy score & 0.683 & $+0.002$ \\
point $+$ cov.\ whiten & 0.681 & $+0.000$ \\
trace-norm.\ whiten & 0.639 & $-0.041$ \\
corr.\ whitening & 0.626 & $-0.054$ \\
\midrule
hand statistics & 0.829 & $+0.148$ \\
SOFA & 0.619 & $-0.062$ \\
SAPS-I & 0.601 & $-0.080$ \\
\bottomrule
\end{tabular}
\caption{Every atlas recipe graded against a completely untrained encoder under an
identical probe (PhysioNet-2012 mortality, 3 seeds, paired splits). The untrained
floor is $0.681 \pm 0.027$. Two of nine recipes are at or below it, and six of nine
fail to clear it by more than one seed sd. The energy score, which excels on
phase-dynamics tasks, sits at $+0.002$ here.}
\label{tab:pn-untrained}
\end{table}

\section{Additional Tables}\label{app:tables}

\begin{table}[t]
\centering\small
\begin{tabular}{@{}lc@{}}
\toprule
Quantity & mean $\pm$ 95\% CI \\
\midrule
effective rank ($=2K=8$) & $7.91 \pm 0.04$ \\
frequency recall & $1.000 \pm 0.000$ \\
lead--lag sign accuracy & $1.000 \pm 0.000$ \\
lead--lag delay MAE, energy score & $0.0019 \pm 0.0006$ \\
lead--lag delay MAE, point loss & $0.0054 \pm 0.0033$ \\
phase rel.\ MSE @ $\tau{=}160$, energy score & $0.0020 \pm 0.0001$ \\
phase rel.\ MSE @ $\tau{=}160$, point loss & $0.0064 \pm 0.0004$ \\
MLP rel.\ MSE @ $\tau{=}160$, point loss & $3.23 \pm 0.52$ \\
\bottomrule
\end{tabular}
\caption{Core synthetic claims, 5 fixed seeds, $95\%$ CIs as
$t_{0.975,4}\,\hat\sigma/\sqrt{5}$ with $t_{0.975,4}=2.776$. The phase
rows above the MLP row are trained with the energy score and the point loss as
labelled; \emph{the MLP twin is trained with the point loss in both sweeps}, so the
like-for-like extrapolation separation at $\tau{=}160$ is the point-loss pair,
$3.23/0.0064 \approx 505\times$, not the cross-objective $1600\times$. Either way
the CIs do not overlap.}
\end{table}

\paragraph{The fixed-DFT control.} The main text reports that the $|z|$ probe beats a
fixed-DFT control on 5 of 8 datasets. That control is a separate single-seed run
(\texttt{runs/week2\_uea\_point\_balanced}), not the 3-seed protocol of
Table~\ref{tab:uea}.
Probe against control: Epilepsy $0.978/0.971$, Heartbeat $0.717/0.620$, NATOPS
$0.833/0.694$, SelfRegulationSCP1 $0.652/0.563$, UWaveGestureLibrary $0.738/0.475$
(five wins); Cricket $0.944/0.986$ and FingerMovements $0.570/0.590$ (two losses);
BasicMotions $0.925/0.925$ (tie).

\paragraph{Reading the UEA table honestly.} Three qualifications, none of which we
want a reader to have to reconstruct.

\emph{Representation width.} The probe consumes \texttt{series\_features}, which returns
one amplitude per channel per mode, so its input dimension is $32C$ rather than $32$.
On the four datasets where the probe leads TS2Vec, that dimension is $96$ on Epilepsy,
$768$ on NATOPS, $1952$ on Heartbeat, and $896$ on FingerMovements, larger than
TS2Vec's $320$ on three of the four. Only on Epilepsy is the lead achieved with a
smaller representation.

\emph{One of the four leads is below its own majority baseline.} Heartbeat's
majority class is $0.722$ and the probe reaches $0.702$, so leading TS2Vec's $0.670$
there means only that both representations fail to beat a constant classifier. We
leave the number in the table and do not count it as a win.

\emph{The split is not statistically separated.} At three seeds, none of the four
leads reaches $p < 0.05$ under a Welch $t$-test (Epilepsy $p{=}0.10$, Heartbeat
$p{=}0.19$, FingerMovements $p{=}0.43$, NATOPS $p{=}0.44$), while two of the four
deficits do (BasicMotions $p{=}0.008$, UWaveGestureLibrary $p{=}0.002$; Cricket
$p{=}0.17$, SelfRegulationSCP1 $p{=}0.07$). The defensible statement is that a
label-free amplitude profile is in the same range as a purpose-built contrastive
representation on these eight datasets, with two significant losses and no
significant wins, and that both trail the supervised MiniRocket reference on six of
the eight.

\begin{table}[t]
\centering\scriptsize
\setlength{\tabcolsep}{1.6pt}
\begin{tabular}{@{}lrcccc@{}}
\toprule
Dataset & $C$ & $|z|$ probe & TS2Vec & MiniRocket & maj. \\
\midrule
BasicMotions &  6 & $0.933 \pm .012$ & $0.992 \pm .012$ & $1.000 \pm .000$ & 0.250 \\
Epilepsy &  3 & $\mathbf{0.986 \pm .006}$ & $0.964 \pm .012$ & $1.000 \pm .000$ & 0.268 \\
Cricket &  6 & $0.963 \pm .013$ & $0.981 \pm .007$ & $0.963 \pm .007$ & 0.083 \\
NATOPS & 24 & $\mathbf{0.865 \pm .022}$ & $0.844 \pm .025$ & $0.924 \pm .014$ & 0.167 \\
SelfRegSCP1 &  6 & $0.621 \pm .036$ & $0.708 \pm .012$ & $0.911 \pm .016$ & 0.502 \\
Heartbeat & 61 & $0.702 \pm .024$ & $0.670 \pm .014$ & $0.737 \pm .004$ & \emph{0.722} \\
FingerMov. & 28 & $\mathbf{0.553 \pm .017}$ & $0.527 \pm .037$ & $0.513 \pm .048$ & 0.510 \\
UWaveGest. &  3 & $0.737 \pm .020$ & $0.898 \pm .012$ & $0.939 \pm .008$ & 0.125 \\
\bottomrule
\end{tabular}
\caption{UEA classification \citep{bagnall2018uea}, official train/test split,
3-seed mean $\pm$ population sd (\texttt{ddof}$=$\texttt{0}, which understates the
$n{=}3$ sample sd by about $18\%$; the convention is the same in every column).
The $|z|$ probe (point loss, balanced) and TS2Vec \citep{yue2022ts2vec} use the
\emph{identical} probe protocol (per-series normalization, standardized balanced
logistic regression); TS2Vec runs the authors' official UEA settings (320-dim
representations, full-series encodings). MiniRocket
\citep{dempster2021minirocket} is the supervised reference and is measured here, not
transcribed (\texttt{aeon} 1.5.0 MiniRocket $+$ \texttt{RidgeClassifierCV}, same
split, same three seeds). Bold marks $|z|$-probe wins over TS2Vec that also clear
the majority baseline. $C$ is the channel count, which sets the probe's input
dimension at $32C$.}
\label{tab:uea}
\end{table}

\begin{table}[t]
\centering\small
\setlength{\tabcolsep}{3pt}
\begin{tabular}{@{}llcccc@{}}
\toprule
& $h$ & PhaseJEPA & DLinear & ridge & s.\ naive \\
\midrule
ETTh1 & 96  & $0.426 \pm .004$ & $\mathbf{0.382 \pm .000}$ & \underline{0.382} & 0.504 \\
      & 192 & $0.455 \pm .003$ & $\mathbf{0.437 \pm .001}$ & \underline{0.435} & 0.579 \\
      & 336 & $\mathbf{0.474 \pm .003}$ & $0.493 \pm .012$ & 0.478 & 0.650 \\
ETTh2 & 96  & $\mathbf{0.309 \pm .001}$ & $0.310 \pm .006$ & \underline{0.275} & 0.371 \\
      & 192 & $\mathbf{0.380 \pm .002}$ & $0.438 \pm .019$ & \underline{0.353} & 0.452 \\
      & 336 & $\mathbf{0.435 \pm .001}$ & $0.497 \pm .036$ & \underline{0.417} & 0.532 \\
ETTm1 & 96  & $0.426 \pm .006$ & $\mathbf{0.344 \pm .000}$ & 0.355 & 0.419 \\
      & 192 & $0.447 \pm .005$ & $\mathbf{0.382 \pm .001}$ & 0.390 & 0.456 \\
      & 336 & $0.467 \pm .005$ & $\mathbf{0.416 \pm .003}$ & 0.424 & 0.496 \\
ETTm2 & 96  & $0.213 \pm .000$ & $\mathbf{0.185 \pm .001}$ & \underline{0.184} & 0.267 \\
      & 192 & $\mathbf{0.268 \pm .000}$ & $0.271 \pm .011$ & \underline{0.249} & 0.323 \\
      & 336 & $\mathbf{0.321 \pm .001}$ & $0.358 \pm .015$ & \underline{0.308} & 0.376 \\
\bottomrule
\end{tabular}
\caption{ETT forecasting \citep{zhou2021informer}: 96-in, channel-averaged MSE,
train-split normalization, stride-1 test windows over the Informer/DLinear splits.
PhaseJEPA and DLinear \citep{zeng2023dlinear} are 3 seeds, mean $\pm$ population sd
(\texttt{ddof}$=$\texttt{0}); \emph{the ridge and seasonal-naive columns are single
deterministic runs and carry no spread}. Bold marks the better of PhaseJEPA and
DLinear, the pairwise comparison the main paper reports: PhaseJEPA takes 6 of 12,
with the rate rising by horizon ($1/4$, $2/4$, $3/4$ at $h = 96, 192, 336$). DLinear
is retrained at every horizon while PhaseJEPA fits one readout, queried at each $h$.
Underlining marks the cells where the plain channel-independent ridge beats
\emph{both} learned models, which is $8$ of $12$; against PhaseJEPA alone the ridge
wins $11$ of $12$, losing only ETTh1 at $h{=}336$. The 6-of-12 headline is scoped to
DLinear and should be read that way.}
\end{table}

\paragraph{ETT protocol details.} The table above is generated by
\texttt{experiments/week8\_ett\_protocol.py} with \texttt{--blocks 0}
(\texttt{runs/week9\_ett\_blocks0}): one ridge solve on rotated latents, queried at
all three horizons over stride-1 test windows on the Informer/DLinear splits (the
DLinear column reproduces its published ETTh1 $h{=}96$ value, certifying the splits
and normalization).

Two protocol specifics should be noted. \emph{(i) Test-window counts.} The
window index is built once at the largest horizon, $336$, and shorter horizons are
truncated to that count ($2545$ ETTh windows versus $2785$ at $h{=}96$ and $2689$ at
$h{=}192$; $11185$ versus $11425$ and $11329$ on ETTm), whereas DLinear is scored on
its full per-horizon window set. \emph{(ii) Normalization asymmetry.} PhaseJEPA's
readout and the ridge both apply per-window mean centering (subtracting the context
mean before fitting and adding it back at prediction time, a RevIN-lite correction for
level drift), while DLinear follows the authors' architecture and absorbs level drift
through its trend head instead. This centering favors the two centered models on
level-drifting series independently of representation quality.

\section{Failure Atlas: Per-Seed Verification and Probe Scope}\label{app:atlas-seeds}

The main paper's Table~2 reports nine recipes, each pinned to an explicit configuration
and trained across three seeds by a single script in the code repository
(\texttt{experiments/week8\_atlas\_verify.py}, \texttt{runs/week8\_atlas\_verify}).
Table~\ref{tab:atlas-verify} reports the per-seed $\erank$ and scale values.

\paragraph{Configuration sensitivity and seed stability.} Explicit pinning of
\texttt{whitening\_kind} and \texttt{nll\_beta} is essential because whitening variant
choice changes latent geometry dramatically: holding all other settings fixed on the
same data, covariance, trace-normalized, and correlation whitening land at $\erank$
$2.1$, $41.5$, and $90.8$, respectively. Across the three seeds, eight of the nine
pinned recipes are tightly reproducible; trace-normalized whitening is seed-unstable,
spanning $\erank$ $7.0$--$43.3$, so its mean describes no single run. Every whitening
variant collapses latent \emph{scale} into $0.13$--$0.28$ across all seeds (versus
$0.68$ for point$+$SIGReg and $0.92$--$0.94$ for SIGReg-heavy), while correlation
whitening inflates rank to $\approx 90$ precisely while scale collapses ($0.14$--$0.16$).
Four recipes (the two plain-NLL rows, $\beta$-NLL, and energy score) sit at
$\erank\ 1.0$, indicating phase-circle collapse since any nondegenerate phase code has
$\erank \ge 2$ (and 24\,h ICU windows measure $\erank\ 3.0$--$3.8$).

\begin{table}[t]
\centering\scriptsize
\setlength{\tabcolsep}{2.5pt}
\begin{tabular}{@{}lll@{}}
\toprule
Recipe (pinned, 3 seeds) & $\erank$ (seeds 0 / 1 / 2) & scale (seeds 0 / 1 / 2) \\
\midrule
point $+$ SIGReg      & 2.8 / 2.9 / 3.0    & .68 / .69 / .68 \\
SIGReg heavy          & 12.3 / 10.7 / 11.9 & .92 / .93 / .94 \\
NLL $+$ whiten $+$ density & 1.0 / 1.0 / 1.0 & .28 / .27 / .24 \\
NLL $+$ cov.\ whiten  & 1.0 / 1.0 / 1.0    & .24 / .26 / .23 \\
$\beta$-NLL $+$ whiten& 1.0 / 1.0 / 1.0    & .15 / .17 / .17 \\
energy score          & 1.0 / 1.0 / 1.0    & .29 / .31 / .28 \\
point $+$ cov.\ whiten& 2.1 / 2.6 / 2.0    & .17 / .20 / .17 \\
trace-norm.\ whiten   & 41.5 / 7.0 / 43.3  & .14 / .13 / .16 \\
corr.\ whitening      & 90.8 / 89.5 / 90.5 & .16 / .15 / .14 \\
\bottomrule
\end{tabular}
\caption{Per-seed $\erank$ and latent scale for all nine explicitly pinned failure-atlas
recipes (\texttt{experiments/week8\_atlas\_verify.py}, 3 seeds; 48 complex modes
realified to 96 coordinates, channels pooled, centered). Every whitening variant
collapses latent scale into $0.13$--$0.28$; trace-normalized whitening is seed-unstable
in rank.}
\label{tab:atlas-verify}
\end{table}

\subsection{The atlas is graded on a magnitude-only probe}
\label{app:atlas-magnitude}

There is a scoping limitation in how the atlas is validated downstream. The PhysioNet
probe features are built as \texttt{model.encoder(xb).abs()}
(\texttt{phasejepa/realdata.py}, line 241), discarding phase before the classifier sees
the latent so the probe stays shift-invariant to window start time. Consequently, the
probe reports only on the \emph{scale} axis of the atlas and cannot directly evaluate
the \emph{rank} axis, because effective rank of a phase code depends strongly on phase
geometry.

\paragraph{Calibrating what $\erank$ reads on a phase code.} We measured this directly
with the repository's own \texttt{effective\_rank} at the batch size and latent width
used throughout ($B{=}128$, $D{=}48$), on synthetic codes with a single live mode.
\emph{One} mode with uniform, independent phase reads $\erank \approx 2.0$, because a
complex coordinate with free phase spans a two-dimensional real plane. The same single
mode with its phase pinned to a line reads exactly $1.0$. Interpolating with a von
Mises phase distribution of concentration $\kappa$ gives $\erank$
$1.99$, $1.67$, $1.20$, $1.04$ at $\kappa = 1, 3, 10, 100$.

Two things follow. First, $\erank \ge 2$ for \emph{any} nondegenerate phase code, so
$\erank$ in $(1,2)$ is not a count of sources at all; it is a readout of phase
concentration. Second, four of the nine atlas recipes sit at $\erank\ 1.00$--$1.04$
(NLL$+$whiten, NLL$+$whiten$+$density, $\beta$-NLL$+$whiten, and the energy score). By this
calibration those rows have not merely become low-rank, they have lost the phase
circle: the latent has collapsed onto a line, which is the strongest possible statement
of the ``rank-one concentration'' regime and a sharper one than the table's $\erank\ 1.0$
conveys on its own.

\paragraph{Why this matters for the atlas's conclusions.} The rank-axis claims in the
atlas rest on $\erank$ measured on the latent, which is sound. The claims that connect a
recipe's atlas position to its \emph{usefulness} rest on the PhysioNet probe, which
cannot see phase and therefore cannot detect the difference between a code at
$\erank\ 1.0$ (phase collapsed) and one at $\erank\ 2.0$ (one healthy mode). Together
with the untrained-encoder floor of \S\ref{app:pn-untrained}, this is why we present the
atlas as a characterization of \emph{training dynamics}, which it measures directly, and
not as a downstream ranking of recipes, which it is not instrumented to measure. A probe
that consumes $(|z|, \cos\arg z, \sin\arg z)$, or a phase-sensitive task, is the obvious
next experiment and we have not run it.

\section{Calibration of the $\chi^2$ Novelty Score}\label{app:chi2}

SIGReg shapes the encoder marginal towards $\mathcal N(0,I)$, so $\|z\|^2$ is a
natural fit-free novelty statistic. We measured its calibration directly: train on
normal data only, then on \emph{held-out normal} data compare the empirical exceedance
rate of a nominal-$\alpha$ threshold against $\alpha$ (3 seeds).

With the nominal $2CD$ degrees of freedom the test is badly anti-conservative
(Table~\ref{tab:chi2}): a nominal $5\%$ threshold fires on $26\%$ of normal tone
windows and $58\%$ of normal SMD windows. The reason is structural rather than a
training failure. Marginal normality of one-dimensional projections does not make
latent coordinates independent, and $\|z\|^2$ is a quadratic form in correlated
coordinates. Its null is therefore a \emph{scaled} $\chi^2_\nu$ with
Welch--Satterthwaite degrees of freedom
$\nu = (\mathrm{tr}\,M)^2/\mathrm{tr}(M^2)$ and scale $\mathrm{tr}\,M/\nu$, where
$M = \mathbb E[z z^\top]$ is estimated on training normal data alone (no anomalies,
no labels). That $\nu$ is a participation-ratio dimension, the same
effective-dimension quantity the rank law concerns, and on tones it comes out at
$\nu = 8.0 \pm 0.0$, exactly the planted $2K$, against a nominal count of $192$.
Used with $\nu$, the threshold becomes valid but conservative: $0.019$ observed at
$\alpha = 0.05$ on tones, and essentially zero on SMD, where $\nu \approx 3.6$
against a nominal $2432$. The honest summary is that the statistic is free and gives
a \emph{valid} fit-free threshold once its degrees of freedom are the effective
dimension, not that it is exactly calibrated; the anomaly-detection results
themselves use the threshold-free VUS-PR and so do not depend on this.

\begin{table}[t]
\centering\small
\setlength{\tabcolsep}{4pt}
\begin{tabular}{@{}lcccc@{}}
\toprule
& \multicolumn{2}{c}{tones}
& \multicolumn{2}{c}{SMD} \\
& \multicolumn{2}{c}{$\nu{=}8.0$, $2CD{=}192$}
& \multicolumn{2}{c}{$\nu{=}3.6$, $2CD{=}2432$} \\
\cmidrule(lr){2-3}\cmidrule(lr){4-5}
$\alpha$ & nom.\ dof & eff.\ dof & nom.\ dof & eff.\ dof \\
\midrule
0.100 & 0.295 & \textbf{0.072} & 0.598 & \textbf{0.010} \\
0.050 & 0.263 & \textbf{0.019} & 0.585 & \textbf{0.000} \\
0.010 & 0.208 & \textbf{0.000} & 0.559 & \textbf{0.000} \\
0.001 & 0.156 & \textbf{0.000} & 0.536 & \textbf{0.000} \\
\bottomrule
\end{tabular}
\caption{Empirical false-alarm rate on held-out \emph{normal} data against the
nominal level, 3-seed means. The nominal-dof test over-fires by an order of
magnitude; the effective-dof test controls the error rate conservatively.}
\label{tab:chi2}
\end{table}

\section{Super-Resolution: Boundary and Classical Baselines}\label{app:music}

\begin{figure*}[t]
\centering
\includegraphics[width=0.90\textwidth]{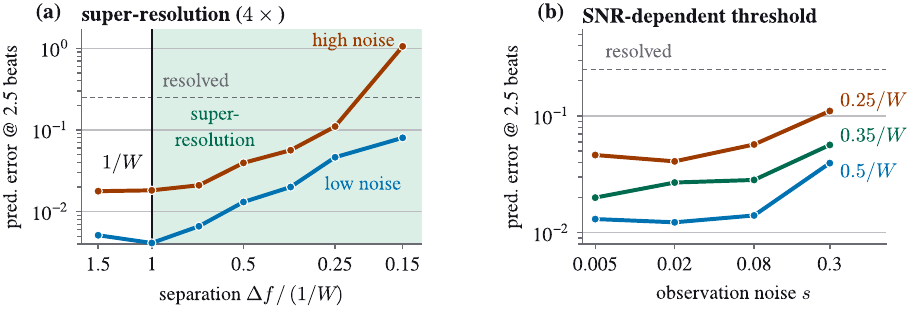}
\caption{Super-resolution: the learned boundary. (a) Two-tone
prediction error at $2.5$ beat periods vs.\ separation $\Delta f$ (in units of
$1/W$; harder to the right). The model resolves well into the sub-Rayleigh region
(shaded), down to $0.15/W$ at low noise and $0.25/W$ at high, $4$ to $7\times$ below the classical single-window
limit. (b) At fixed sub-Rayleigh separations, error against observation noise. The
boundary is non-monotone across our four noise levels and each cell is a single run, so
we read this as locating the threshold, not as measuring its SNR scaling (text).}
\label{fig:superres}
\end{figure*}

Sub-Rayleigh frequency recovery is a solved classical problem given sufficient SNR
\citep{schmidt1986music,candes2014superres}, so the super-resolution experiment must
be read as a test of Lemma 2, not as a capability claim. On the identical
grid ($W{=}64$, $f_0 = 0.05$, 20 trials per cell) we ran a zero-padded periodogram, and
MUSIC \citep{schmidt1986music} with the true model order supplied, on one window
(forward--backward spatial smoothing, $L = W/2$) and on a covariance averaged over 256
windows, the fair analogue of PhaseJEPA, which also sees many windows.
Table~\ref{tab:music} reports, for the classical estimators, the smallest separation
resolved in at least half of the trials. Fig.~\ref{fig:superres} shows the learned
model's own boundary, and the periodogram confirms that $1/W$ is the right classical
reference. Given the true model order, the many-window MUSIC variant matches or beats
PhaseJEPA at every noise level. Single-window MUSIC is the sharper estimator at low
noise but degrades steadily, reaching $0.70/W$ at $s=0.3$.

\paragraph{Scope of the PhaseJEPA super-resolution column.} Three methodological points
clarify Table~\ref{tab:music}.

\emph{Per-noise boundary.} At each noise level $s = 0.005 / 0.02 / 0.08 / 0.3$, the
smallest resolved separation is $0.15 / 0.25 / 0.15 / 0.25$ in units of $1/W$. This
non-monotone pattern indicates that at $\Delta f = 0.15/W$ the single training run
sits right at its resolution threshold and falls on either side across cells.

\emph{Trial count.} The 20 trials per cell apply to the periodogram and the two MUSIC
variants, whereas the PhaseJEPA column is one full pretrain per cell at seed 0
(\texttt{experiments/superres\_boundary.py}) and should be read as a single draw.

\emph{Non-commensurable criteria.} Classical trials test frequency identification
(both frequency estimates within $\Delta f/4$ of truth and separated by $>\Delta f/2$),
whereas PhaseJEPA tests behavioral beat extrapolation (relative MSE $< 0.25$ at $2.5$
beat periods). The columns therefore locate the learned threshold relative to classical
references rather than ranking estimators.

\begin{table}[t]
\centering\small
\setlength{\tabcolsep}{4pt}
\begin{tabular}{@{}lcccc@{}}
\toprule
noise $s$ & p'gram & MUSIC-1 & MUSIC-256 & ours \\
\midrule
0.005 & 1.50 & \textbf{0.15} & \textbf{0.15} & \textbf{0.15} \\
0.020 & 1.00 & 0.25 & \textbf{0.15} & 0.25 \\
0.080 & 1.00 & 0.35 & \textbf{0.15} & \textbf{0.15} \\
0.300 & 1.00 & 0.70 & \textbf{0.25} & \textbf{0.25} \\
\bottomrule
\end{tabular}
\caption{Smallest resolved separation $\Delta f$ in units of the Rayleigh limit
$1/W$ (lower is better; $<1$ is sub-Rayleigh). Classical subspace estimation
super-resolves at least as well as the learned representation. The three classical
columns are the smallest $\Delta f$ resolved in $\ge\!10$ of $20$ trials, with
resolution meaning both frequency estimates within $\Delta f/4$ of truth and
separated by more than $\Delta f/2$. The ``ours'' column is a \emph{single} run per
cell at seed 0, with resolution meaning relative MSE below $0.25$ on a forecast at
$2.5$ beat periods; the two criteria are not commensurable and the column is
non-monotone in noise (text).}
\label{tab:music}
\end{table}

\section{TSB-AD-M Per-Domain Results}\label{app:tsbad}

All 200 TSB-AD-M series, per-series unsupervised protocol (train prefix from the
filename), official VUS-PR \citep{paparrizos2022vus,tsbad2024}. PhaseJEPA uses the objective-matched
scorer (multi-$\tau$ prediction error $+$ $\chi^2$ latent norm, SIGReg-point
training); the baseline is first-difference $L_2$. The phase-structured domains
(Medical, Sensor) beat the first-difference baseline by clear margins (not a
dedicated detector, which scores higher); the level-shift domains (Facility,
Environment) favor a difference detector that nearly saturates there. This is the
split we report per domain rather than as a
Facility-weighted aggregate.

\begin{table}[t]
\centering\small
\begin{tabular}{@{}lccc@{}}
\toprule
Domain & \# series & wins & mean VUS-PR (ours / diff) \\
\midrule
Medical & 49 & \textbf{42} & \textbf{0.128} / 0.080 \\
Sensor & 78 & \textbf{58} & \textbf{0.129} / 0.071 \\
Facility & 50 & 6 & 0.107 / 0.531 \\
Environment & 13 & 0 & 0.875 / 0.985 \\
HumanActivity & 9 & 3 & 0.031 / 0.105 \\
Finance & 1 & 0 & 0.082 / 0.151 \\
\midrule
overall & 200 & 109 & 0.167 / 0.250 \\
\bottomrule
\end{tabular}
\caption{TSB-AD-M by domain (official VUS-PR at the library's default buffer of
$100$; wins = \# series where PhaseJEPA $>$ first-difference baseline). The detector
comparison below is scored at buffer $0$ and its numbers are not on this scale.}
\end{table}

\paragraph{Against real detectors.} Beating a first-difference baseline is a low bar,
so we also scored purpose-built detectors from the TSB-AD suite through one identical
pipeline (MinMax score scaling, official \texttt{get\_metrics} VUS-PR)
on the Medical$+$Sensor split (Table~\ref{tab:addet}). PhaseJEPA is comfortably
mid-pack: it outscores the first-difference baseline by $1.5\times$ and edges EIF,
and is beaten by $1.8$ to $3.0\times$ by IForest, KMeansAD, and PCA. We report this
rather than hide it because the claim being made is not that the $\chi^2$ statistic is
a competitive detector. It is that a valid novelty score falls out of the
representation at zero marginal cost and needs no anomaly labels to threshold; a
practitioner who wants detection performance should run a detector. We make no
rank-law claim here: across the $200$ series of the per-domain table, effective rank
and the log ratio of our score to the first-difference baseline correlate at
$r=-0.42$ raw, but at $r=-0.03$ ($p=0.66$) once baseline difficulty is controlled for,
the raw figure being an artifact of a baseline that nearly saturates on the
high-rank domains. Effective rank predicts where PhaseJEPA wins at forecasting; we
find no evidence that it carries over to detection.

\paragraph{Three caveats on Table~\ref{tab:addet}.} \emph{(i) It is a prefix, not a
sample.} The sweep runs the Medical$+$Sensor series in benchmark (filename) order and
was stopped for time, so the table covers the first $85$ of $127$ series
rather than a subsample, and the two splits it draws on are not covered equally
($43$ Medical, $42$ Sensor, against $49$ and $78$ in the full split). Prefix means are
not stable: at $28$ series PhaseJEPA read $0.113$ against first-difference $0.070$,
a ratio of $1.6\times$, and KMeansAD led PCA; by $85$ the same quantities are $0.084$,
$0.055$, $1.5\times$, and PCA leads. The ordering of PhaseJEPA against the
first-difference baseline and against EIF has been stable throughout, and the
two-to-threefold gap to the dedicated detectors has been stable throughout; the
individual means have not. Read the table as evidence for the ordering, not for the
values.

\emph{(ii) Five of the nine requested detectors never ran.} We requested IForest,
PCA, HBOS, KMeansAD, COPOD, EIF, CBLOF, OCSVM, and Sub\_PCA.
HBOS, COPOD, CBLOF, OCSVM and Sub\_PCA returned ``Model function
\texttt{run\_<name>} is not defined'' from the pinned TSB-AD model wrapper on every
series and produced no scores at all. The comparison therefore consists of exactly
four TSB-AD detectors, IForest, PCA, KMeansAD and EIF, and we name them rather than
implying a nine-detector sweep.

\emph{(iii) The two tables use different VUS-PR settings.} Both are the benchmark's
official \texttt{get\_metrics}, but the per-domain table above calls it at the library
default buffer of $100$, while this table passes a per-series window from
\texttt{find\_length\_rank}. On multivariate input \texttt{find\_length\_rank} returns
$0$ by construction, so every series here is scored at buffer $0$: VUS-PR degenerates
from a volume averaged over buffer widths $0$ to $100$ down to the single slice at
zero tolerance, which is a strictly harsher range-aware score. Note that buffer $0$ is
what the benchmark's own driver selects for multivariate input, so this table follows
the official multivariate path and the per-domain table above does not. That is why the
same model reads $0.128$ on Medical in the per-domain table and $0.084$ here. The two
numbers are consistent, not contradictory, and neither should be quoted without its
buffer setting.

\begin{table}[t]
\centering\small
\begin{tabular}{@{}lc@{}}
\toprule
Method & mean VUS-PR \\
\midrule
PCA & \textbf{0.248} \\
KMeansAD & 0.180 \\
IForest & 0.149 \\
\midrule
\textbf{PhaseJEPA} ($\chi^2$ + multi-$\tau$) & 0.084 \\
EIF & 0.065 \\
first-difference & 0.055 \\
\bottomrule
\end{tabular}
\caption{PhaseJEPA against the four TSB-AD detectors that ran, on the first $85$ of
the $127$ Medical$+$Sensor series in benchmark order (the sweep was stopped for
time), all scored through the identical official VUS-PR pipeline at buffer $0$.
Five further requested detectors errored on every series and are absent; the
per-domain table uses buffer $100$ and is not directly comparable. See the caveats in
the text. The free score is mid-pack, not competitive with dedicated detectors.}
\label{tab:addet}
\end{table}

\section{Expanded Scaling Screen}\label{app:scaling}

The rank-law scaling correlation (main paper, Fig.~3) is measured over eighteen
coupled multivariate systems with the identical low-cost protocol: a 1500-step
PhaseJEPA pretrain at $W{=}64$, gap ${\le}16$, forecast horizon $h{=}16$, then
held-out effective rank and forecast MSE against a linear baseline on the same
windows. Test windows are strided by 97 samples, coprime with the daily period at
hourly sampling, so that evaluation is not locked to one phase of the diurnal cycle.
The systems are the eight of the original screen; six real datasets, one per domain,
from TSB-AD-M / SMD with the anomaly-label column dropped: Daphnet (gait
accelerometry), GHL (gasoil-heating-loop sensors), Exathlon (Spark cluster metrics),
SMD (server telemetry), and two MIT-BIH ECG recordings (MITDB, SVDB); and the four
ETT series, screened only after the $\erank \approx 10$ boundary had been fixed. The
Stringer recording is listed at $C = 1000$ because the screen truncates every system
to its first $1000$ channels to bound memory; the recording itself has $9392$
simultaneously recorded neurons, so that row is a fixed $1000$-neuron subset and not
the full population.

\paragraph{Two linear baselines.} The original screen compared against a
\emph{channel-independent} ridge: each channel's own history predicts its own future.
That leaves open whether high-rank wins are nonlinear-beats-linear or merely
multivariate-beats-univariate, since PhaseJEPA sees all channels. We therefore add a
reduced-rank vector autoregression that sees everything PhaseJEPA sees: a linear map
from the joint history of the top-$r$ channel principal components ($r \le 256$, 16
lags) to the future of \emph{all} channels, with per-window mean centering as in the
univariate ridge and ridge strength selected on a held-out tail of the training split.
Compression is input-side only, so no reconstruction loss is charged to it, and for
$C \le r$ it is an exact VAR on the window.

Neither baseline dominates. The VAR is much the stronger model on the high-rank
systems where our claim lives (Lorenz-96 $0.061$ vs.\ $0.076$; MITDB $0.500$ vs.\
$0.683$), while the per-channel ridge wins where long single-channel history matters
more than cross-channel coupling (Kolmogorov, solar, GHL). We therefore score every
system against \emph{whichever of the two is stronger there}, which is the most
conservative comparison available and the one plotted in the main paper.

\paragraph{The correlation survives it.} All eighteen systems are run at three seeds
and the statistics below are on the seed means. \emph{The correlation is computed
between $\erank$ and the \emph{logarithm} of the error ratio}
(\texttt{week8\_ranklaw\_rule.py}), which is the natural scale for a ratio and the
scale on which the partial correlations and the leave-one-out range are also taken;
on the raw ratios printed in Table~\ref{tab:screen-seeds} the same correlation is
$r = -0.62$ ($p = 0.0058$). Against the better of the two baselines per system,
$r = -0.68$ ($p = 0.0021$; Spearman $\rho = -0.44$; leave-one-out
$r \in [-0.45, -0.73]$); against the univariate baseline alone $-0.72$, against the
multivariate alone $-0.67$. Nor is $\erank$ standing in for a trivial covariate:
partial correlations controlling for channel count, series length, and the baseline's
own MSE are $-0.69$, $-0.70$ and $-0.59$, and $-0.67$ controlling for all three at
once. Against the best linear model available on each system PhaseJEPA wins 3 of
18, namely Lorenz-96, SVDB, and the Stringer cortical recording, at $\erank$ $13.0$,
$16.8$ and $8.58$; the third of these is the lowest-rank win and it sits just
\emph{below} $8.6$, so the correct statement is $\erank \ge 8.5$, not $\ge 8.6$. That
is the law's content: rank says where the learned representation can beat linear baselines, not that it always
does.

\paragraph{How much the boundary is worth, against a constant.} Evaluating the
empirical $\erank\approx 10$ boundary against the constant majority-outcome rule
clarifies its scope as a diagnostic rather than an a-priori screen. Read as a rule,
``use PhaseJEPA above $\erank\ 10$, linear below'' gets $14$
of $18$ systems right against the best-of-both baseline: the linear model wins $12$ of
the $13$ systems below the boundary (geometric-mean relative error $1.25$) and
PhaseJEPA takes $2$ of the $5$ above it ($0.93$). But the constant rule ``linear
always wins'' gets $15$ of $18$ right against that same baseline, because PhaseJEPA
wins only $3$ systems in total. Against a best-of-both baseline the rank rule does
\emph{not} beat the constant.

It does against each baseline taken on its own, which is the comparison a practitioner
choosing one model faces. Against the univariate ridge, the rule gets $14$ of $18$
against the constant's $13$; against the reduced-rank VAR, $14$ against $11$. The
boundary is also insensitive: $10$, $11$ and $12$ give identical splits, and $9$ costs
one system. So the honest scope is that $\erank$ carries real information about where
the representation beats linear baselines, enough to beat a constant against either single baseline and
enough to survive the confound controls, and not enough to beat an oracle that gets to
pick the better of two linear models on every system. We would rather bound the claim
here than have it bounded for us.

\begin{table}[t]
\centering\footnotesize
\setlength{\tabcolsep}{3pt}
\begin{tabular}{@{}llrcc@{}}
\toprule
Dataset & domain & $C$ & $\erank$ & ours/uni.\ /\ ours/VAR \\
\midrule
Daphnet     & gait      &    9 & $5.2 \pm 0.5$  & 1.13 / 1.11 \\
solar       & PV        &  137 & $5.6 \pm 0.5$  & 1.16 / 1.80 \\
ETTh2       & power     &    7 & $7.0 \pm 0.2$  & \textbf{0.94} / 1.01 \\
exchange    & finance   &    8 & $7.1 \pm 0.6$  & 1.24 / 1.19 \\
Exathlon    & cluster   &   19 & $7.2 \pm 0.4$  & 1.09 / \textbf{0.97} \\
GHL         & sensors   &   19 & $7.9 \pm 0.4$  & 1.26 / 1.72 \\
ETTh1       & power     &    7 & $8.0 \pm 0.9$  & 1.18 / \textbf{0.94} \\
electricity & power     &  321 & $8.2 \pm 0.2$  & 1.50 / 1.48 \\
SMD         & server    &   38 & $8.5 \pm 0.7$  & 1.24 / 1.30 \\
stringer    & cortex    & 1000 & $8.6 \pm 0.6$  & \textbf{0.98} / \textbf{0.83} \\
ETTm2       & power     &    7 & $8.8 \pm 0.3$  & 1.17 / 1.28 \\
traffic     & road      &  862 & $9.0 \pm 0.6$  & 1.24 / 1.24 \\
ETTm1       & power     &    7 & $9.8 \pm 0.6$  & 1.06 / 1.10 \\
kolmogorov  & turbulence&  512 & $12.1 \pm 0.3$ & 1.14 / \textbf{0.62} \\
MITDB       & ECG       &    2 & $12.8 \pm 0.3$ & \textbf{0.89} / 1.22 \\
l96         & chaos     &  256 & $13.0 \pm 0.2$ & \textbf{0.71} / \textbf{0.90} \\
era5        & weather   &  600 & $14.1 \pm 0.6$ & 1.00 / \textbf{0.89} \\
SVDB        & ECG       &    2 & $16.8 \pm 0.8$ & \textbf{0.55} / \textbf{0.46} \\
\bottomrule
\end{tabular}
\caption{The eighteen-system screen, 3-seed means ($\pm$ population sd on $\erank$,
\texttt{ddof}$=$\texttt{0}), sorted by
predictable rank: forecast MSE relative to the univariate ridge and to the tuned
reduced-rank VAR (bold =
PhaseJEPA wins that comparison). The main paper scores against the stronger of the
two on each system. Correlations in the text are taken on the logarithm of these
ratios. Stringer is a $1000$-channel truncation of a $9392$-neuron recording. Low
rank in the representation we learn is where capacity stops paying; high rank is where
nonlinearity pays. Rank is measured through our own encoder, so it locates our method's
useful regime rather than bounding what the data contains.}
\label{tab:screen-seeds}
\end{table}

\section{Beyond Time: Spatial Translation}\label{app:spatial}

Nothing in the PhaseJEPA recipe is specific to time: whenever the transformation
relating two views is a known commutative group, the predictor can be that group's
unitary representation. We test this on 2-D spatial translation on a periodic field
(summarized in \S6 of the main paper), whose unitary representation is again diagonal
and indexed by a learnable wavevector per mode,
$P_{(dx,dy)} z = e^{i(k_x dx + k_y dy)} \odot z$.

Everything else is transplanted unchanged: a shared encoder with no pooling and no
striding, since either would impose the shift invariance the phases exist to carry,
which is the 2-D restatement of the no-global-pooling rule; circular convolutions so the encoder
commutes with the periodic shift, a learnable-wavevector 2-D nonuniform DFT as the
final layer so that translation acts \emph{exactly} as a phase rotation, the same
SIGReg marginal constraint, the same point loss, and the same predictor ladder as
control. The data is Kolmogorov flow on its native doubly-periodic $64\times64$ grid,
so a wrap-around shift is an exact group action rather than an approximation. Training
shifts are $\le 4$ grid cells; the last three columns of Table~\ref{tab:spatial} are
pure extrapolation.

The temporal result reappears (Table~\ref{tab:spatial}). Inside the training range the
learned predictor is every bit as good, since flexibility is worth something where it
has been supervised. Outside it, the learned predictor degrades past relative MSE $1$,
i.e.\ worse than predicting zero, while the closed-form group action is flat: at
$4\times$ the training shift the separation is $293\times$ on the 3-seed means, and at
least $148\times$ on every seed taken alone (per-seed relative MSE at shift $16$:
rotation $0.012/0.001/0.002$, learned MLP $1.776/1.016/1.602$, i.e.\ $148$, $1016$ and
$801\times$; \texttt{runs/week8\_spatial\_log.txt}). Identity, the wrong
structure, fails everywhere, exactly as it does on time.

\begin{table}[t]
\centering\small
\setlength{\tabcolsep}{4pt}
\begin{tabular}{@{}lrrrrrr@{}}
\toprule
& \multicolumn{3}{c}{trained} & \multicolumn{3}{c}{extrapolated} \\
\cmidrule(lr){2-4}\cmidrule(lr){5-7}
Predictor & 1 & 2 & 4 & 8 & 12 & 16 \\
\midrule
\textbf{wavevector rot.} & 0.000 & 0.000 & \textbf{0.001} & \textbf{0.002} & \textbf{0.004} & \textbf{0.005} \\
learned MLP & 0.001 & 0.001 & 0.001 & 0.201 & 0.771 & 1.465 \\
identity & 0.011 & 0.039 & 0.151 & 0.548 & 1.074 & 1.648 \\
\bottomrule
\end{tabular}
\caption{Spatial translation on periodic turbulence fields: relative MSE against the
shift magnitude in grid cells, 3 seeds. Training shifts are $\le 4$. The group action
extrapolates flat; the learned predictor does not leave the range it was supervised
on.}
\label{tab:spatial}
\end{table}

\section{Reproducibility}\label{app:repro}

The code repository contains all model, generator, preprocessing, training,
evaluation, and figure scripts, saved result records, dependency specifications,
tests, and a command-by-command reproduction guide.  Public datasets are UEA
\citep{bagnall2018uea}, ETT \citep{zhou2021informer}, PhysioNet-2012
\citep{silva2012physionet}, TSB-AD-M \citep{tsbad2024}, and SMD
\citep{su2019omnianomaly}.  The scaling screen additionally uses the public
Solar-Energy, Exchange-Rate, Electricity, and Traffic arrays released with LSTNet
\citep{lai2018lstnet}, ERA5 anomalies from WeatherBench~2
\citep{rasp2024weatherbench2}, and the cited Stringer cortical recording; its
Kolmogorov and Lorenz-96 controls are generated by the included simulator.  No
proprietary data is used. Dataset sources and access instructions are recorded in
the package, and TSB-AD is pinned to version 1.5 so the reported VUS-PR cannot
silently fall back to a different metric. The TS2Vec baseline uses the authors'
public implementation at a pinned commit with their official UEA hyperparameters
(batch 8, 320-dimensional representations, default iteration rule), trained
unsupervised on each train split; its standard full-series encodings feed the same
per-series normalization and balanced logistic probe as the $|z|$ features, so the
representation is the only variable.

Metrics are matched to the scientific question.  Relative MSE is total squared
prediction error divided by target energy (so predicting zero scores 1), making
horizon and dataset comparisons scale-free; ordinary MSE evaluates forecasts in
normalized data units.  Frequency/delay MAE reports identification error in native
units, frequency recall uses the stated $0.005$ cycles/sample tolerance, and ARI is
invariant to cluster-label permutations.  UEA uses held-out accuracy with a
majority baseline, mortality uses threshold-free AUROC for its imbalanced binary
outcome, and anomaly detection uses the benchmark's range-aware official VUS-PR
\citep{tsbad2024} rather than a pointwise surrogate. Effective rank is defined
formally in the main paper and is used as a dimension diagnostic, not a task score.

Unless an experiment script states an override, the final configuration is AdamW
(learning rate $10^{-3}$, weight decay $10^{-2}$), batch 256, 3000 updates, window
$W{=}64$, gaps sampled uniformly from $[1,32]$, 32 complex modes, 64 hidden units,
64 SIGReg projections, SIGReg weight $0.9$, and eight energy-score samples.  The
frequency range is $[0.005,0.2]$ cycles/sample.  Scaling screens use batch 48 and
1500 updates; TSB-AD-M uses batch 128, $W{=}16$, and 1000 updates.  Configurations
are encoded by the experiment entry points and, for training histories, saved in
the result JSON; the guide's mapping table gives, for each paper figure and each
table, the entry point and the saved record it is drawn from.
Development varied loss and regularizer families as the stated
failure-atlas ablations; shared optimizer settings were fixed on synthetic
validation rather than tuned per benchmark.

ETT follows the standard long-horizon protocol with two stated deviations, both
described in the ETT paragraph above: test windows are indexed at the longest horizon
and truncated to that count at the shorter ones, and PhaseJEPA's readout and the ridge
apply per-window mean centering while DLinear does not. Otherwise it is the
Informer/DLinear train/validation/test splits, train-split normalization, 96-in, and
\emph{stride-1} test windows.  The DLinear baseline is the authors' architecture
(moving-average decomposition, channel-shared linear heads, uniform initialization)
under their training recipe (Adam, batch 32, learning rate $5\times10^{-3}$ halved
each epoch, 10 epochs, validation-selected), retrained per horizon; it reproduces the
published ETTh1 value at $h{=}96$, which is what certifies the splits and
normalization.  The multivariate linear baseline in the scaling screen selects its
ridge strength on a held-out tail of the training split, so it is tuned while
PhaseJEPA is not.

\paragraph{Seeds, error bars, and what ``$\pm$'' means where.} Headline synthetic
results, the predictor ladder, and the core synthetic table use five fixed seeds;
UEA, ETT, the $\chi^2$ calibration, the composition check, the real-waveform
lead--lag, the spatial-translation transplant, the PhysioNet density study and the
atlas re-run use three; the scaling screen is 3-seeded at every one of its eighteen
systems, with correlations computed on the seed means. Single-seed results, all of
them: the capacity sweep, the EMA reference, the TSB-AD-M sweep, the
irregular-sampling study, the fixed-DFT UEA control, the super-resolution boundary
(\texttt{superres\_boundary.py} runs one pretrain per cell at a hard-coded seed 0),
the regime-clustering result (adjusted Rand index $1.0$ against the
identity-predictor reference $0.06$). All nine failure-atlas rows use three seeds.
Two statistical conventions apply: five-seed intervals are $95\%$ CIs computed with
the $t$ quantile $t_{0.975,4} = 2.776$; everywhere else, ``$\pm$'' is a population
standard deviation computed with \texttt{ddof}$=$\texttt{0} (which at $n{=}3$
understates the $n{-}1$ sample sd by about $18\%$), so ``$\pm$'' denotes a CI
half-width in five-seed tables and a standard deviation in three-seed tables.

Experiments ran under Ubuntu 25.10 (Linux kernel 6.17) on an NVIDIA RTX PRO
6000 Blackwell GPU (96 GB) with a 32-core AMD Threadripper PRO 7975WX and 256 GB RAM.
The recorded software environment is Python 3.12.12, PyTorch 2.13.0 (CUDA 13.0),
NumPy 2.5.1, SciPy 1.17.1, scikit-learn 1.8.0, pandas 2.3.3, and Matplotlib 3.11.0.
One measurement does not run in it: the MiniRocket reference needs \texttt{numba},
which requires NumPy $\le 2.3$, so \texttt{experiments/week9\_uea\_minirocket.py}
(\texttt{aeon} 1.5.0) is run in a separate interpreter with a pinned older NumPy. It
touches no PhaseJEPA code and only reads the same UEA \texttt{.ts} files.

\end{document}